\pdfoutput=1
\documentclass[10pt,logo,copyright]{nvidiatechreport}
\usepackage[authoryear,sort&compress,round]{natbib}
\usepackage{parskip}
\usepackage{float}
\usepackage{wrapfig}
\usepackage{array}
\usepackage{adjustbox}
\usepackage{placeins}
\newcommand{\method}{\textbf{ASTER}}
\newcommand{\basemodel}{Cosmos 3}
\newcommand{\robotonly}{Robot-only}
\newcommand{\robothuman}{Robot + Human}
\newcommand{\robotscene}{Robot + Scene/Object}
\newcommand{\wanbaseline}{Wan 2.6-I2V}
\newcommand{\wanmove}{Wan-Move}
\newcommand{\cosmosbaseline}{Cosmos-Predict2.5}
\newcommand{\ctrlworld}{Ctrl-World}
\newcommand{\yamxdof}{YAM-XDof}
\newcommand{\yamabc}{YAM-ABC}
\newcommand{\sgdphysx}{SGD-PhysX}
\newcommand{\behavior}{Behavior-1K}
\newcommand{\geniesim}{GenieSim3.0}

\newcommand{\sensgap}{\Delta_{\mathrm{sens}}}
\newcommand{\zerogap}{\Delta_{\mathrm{zero}}}

\providecommand{\asterColorTheme}{nvidia}
\definecolor{asterOrange}{HTML}{ED6E2F}
\definecolor{asterGreen}{HTML}{76B900}
\newcommand{\asterXaiTheme}{xai}
\ifx\asterColorTheme\asterXaiTheme
  \colorlet{asterAccent}{asterOrange}
\else
  \colorlet{asterAccent}{asterGreen}
\fi
\colorlet{asterBest}{asterAccent!22!white}
\colorlet{asterLight}{asterAccent!9!white}
\newcolumntype{Y}[1]{>{\hsize=#1\hsize\linewidth=\hsize\centering\arraybackslash}X}
\newcommand{\bestcell}{\cellcolor{asterBest}}
\newcommand{\softcell}{\cellcolor{asterLight}}

\renewcommand{\paragraph}[1]{\par\vspace{1mm}\noindent{\bfseries #1}}

\title{ASTER: Interaction Pretraining for Video World Simulator}
\hypersetup{pdftitle={ASTER: Interaction Pretraining for Video World Simulator}}

\author{
  Haoyang~Li$^{\dagger,*}$ \;
  Yu-Wei~Chao \;
  Zhaoshuo~Li \;
  Jinwei~Gu \;
  Tsung-Yi~Lin \;
  Ming-Yu~Liu \;
  Shuran~Song \;
  Kaichun~Mo \\
  \small NVIDIA \\
  {\small \href{https://research.nvidia.com/labs/cosmos-lab/aster/}{\texttt{research.nvidia.com/labs/cosmos-lab/aster}}}
}

\let\origcopyrightext\copyrightext
\renewcommand{\copyrightext}{\unskip\unskip\unskip\footerfont $^{\dagger}$Project lead.\enspace $^{*}$Work done during an internship at NVIDIA.\\ \origcopyrightext}
\begin{document}
\renewcommand{\today}{2026-12-30}
\maketitle
\begingroup
\setlength{\intextsep}{6pt}
\setlength{\abovecaptionskip}{6pt}
\begin{figure}[H]
\centering
\includegraphics[width=\textwidth]{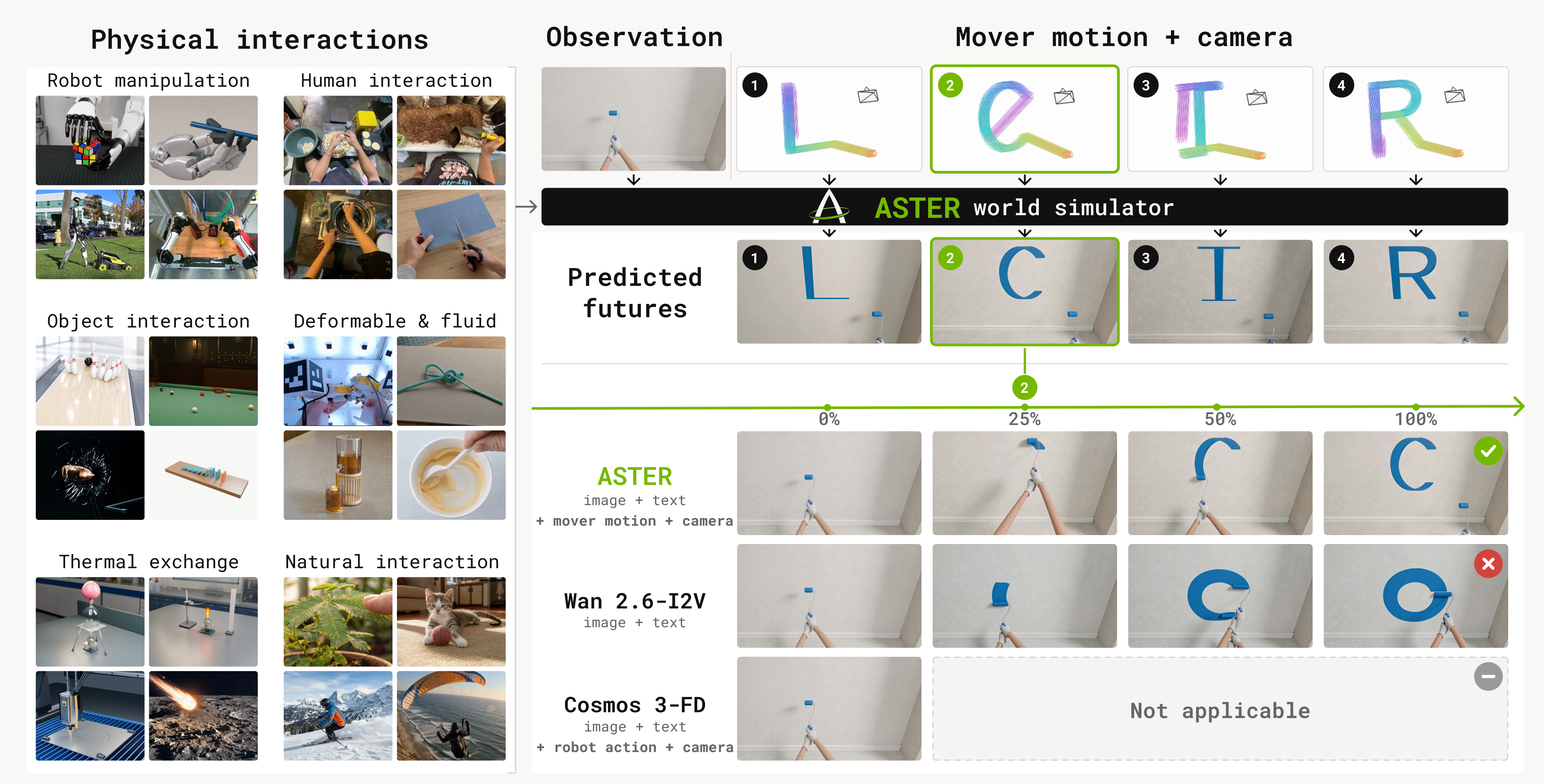}
\caption{\textbf{Specify the mover, predict the response.} \method{} conditions a video model on the point motion of the controlled body and on camera geometry, one action shared by robot, human, and object interactions (left). From one observation, four mover motions give four painted results (top right). Below, the same interaction over time: \method{} lays paint where the roller goes, while a text-conditioned model reaches a similar final image by a path the tool does not explain. \basemodel{}-FD, the backbone's forward-dynamics mode, conditions on a robot action, which this probe does not provide.}
\label{fig:teaser}
\end{figure}
\endgroup

\begin{abstract}
A video world simulator should capture what an action alters across a scene, not merely how the acting body moves. While robot teleoperation, human video, and physics engines offer abundant physical interactions, their disparate action formats have hindered unified training. We present \method{}, an 8B video world simulator that trains jointly on 13 robot, human, and simulated datasets via a single morphology-agnostic action: the point-level 3D motion of the driving entity, the \textit{mover}, paired with camera geometry. The action prescribes the mover; the model predicts its downstream physical effects. \method{} injects this conditioning into a pretrained video transformer via zero-initialized residual streams. Interaction pretraining reduces video prediction error across every evaluated domain by 19.3\% on average, transferring zero-shot to the held-out DROID benchmark. Crucially, non-robotic data outperforms robot-only pretraining in five of six domains. When adapted to painting and cutting, \method{} grounds physical tool-environment contact in 73\% of videos, against 17\% for a text-conditioned baseline.
\end{abstract}
\noindent\begin{minipage}{\linewidth}\abscontent\end{minipage}

\section{Introduction}\label{sec:introduction}
When a gripper pulls a cloth, its trajectory describes where the gripper goes, not how the cloth folds. When a roller coats a wall, its path describes the tool, not the paint it leaves behind (Figure~\ref{fig:teaser}). A video world simulator earns its name on the second half of each statement: conditioned on an initial observation and an action, it must synthesize the physical consequences that the action itself does not spell out.

Video foundation models provide expressive visual priors for this paradigm \citep{yang2024unisim,ball2025genie3,nvidia2026cosmos3}, and the physical experience required to ground them in interaction is abundant. Robot telemetry logs contact and transport, human video captures dexterous manipulation, and physics simulators record collisions, elastodynamics, and granular flow. The challenge lies in their disparate action languages: robots log joint trajectories or end-effector poses, human videos provide hand and tool tracks, and simulators expose object-centric paths. Current practice typically adopts one of two compromises, each forfeiting a critical capability. Action-conditioned simulators formulate actions as the articulated poses of an acting body: joint states or end-effector poses \citep{zhu2024irasim,guo2025ctrlworld}, human skeletal trajectories \citep{bai2025peva}, or a shared robot-human kinematic space \citep{nvidia2026cosmos3}. While precise, this formulation couples control to bodies with known kinematic priors, inherently precluding data driven by passive objects or arbitrary physical entities. Conversely, text- or image-conditioned video models absorb heterogeneous data without restriction, yet offer only coarse control; in our painting and cutting benchmark, 12 of the 20 videos where a competitive text-conditioned baseline reached the target goal did so via physical processes inconsistent with tool motion.

An interface that reconciles specificity with generality must address two fundamental questions:
\paragraph{What should an action specify?}
It must be universally extractable from arbitrary physical sources to enable pooled pretraining across robot, human, and simulated domains. Crucially, it must stop short of the consequence: an action that dictates whole-scene motion trivializes world modeling, whereas one that specifies too little forfeits fine-grained controllability.
\paragraph{How should it enter a pretrained video model?}
It must explicitly ground acting entities spatiotemporally, align natively with the model's visual tokens, and preserve the underlying video prior upon initialization.

We introduce \method{}, a video world simulator designed around unified answers to both questions. \emph{Specify the mover, predict the response.} We formulate action as the point-level 3D motion of the driving entity—the \emph{mover}—which can instantiate as a gripper, human hand, tool, or manipulated object, coupled with camera extrinsic geometry. Robot kinematics, manipulator tracks, and simulated trajectories all project into this unified space, while incorporating camera rays naturally accommodates egocentric and dynamic-viewpoint video. The physical response of everything the mover contacts serves as the prediction target. Unlike embodiment-dependent interfaces \citep{alzayer2026masked,li2026hydra}, this formulation requires no explicit kinematic model, unlocking joint pretraining over human, tool, and object-only demonstrations. \emph{Condition densely, start from zero.} \method{} samples visual features at each point's initial coordinate, splats them along its future trajectory, and injects them alongside camera ray embeddings into the visual tokens via a zero-initialized residual projection. This added stream preserves the base generative prior at initialization without appending external tokens, ensuring sequence length remains independent of point density.

\begin{figure}[!t]
\centering
\includegraphics[width=\linewidth]{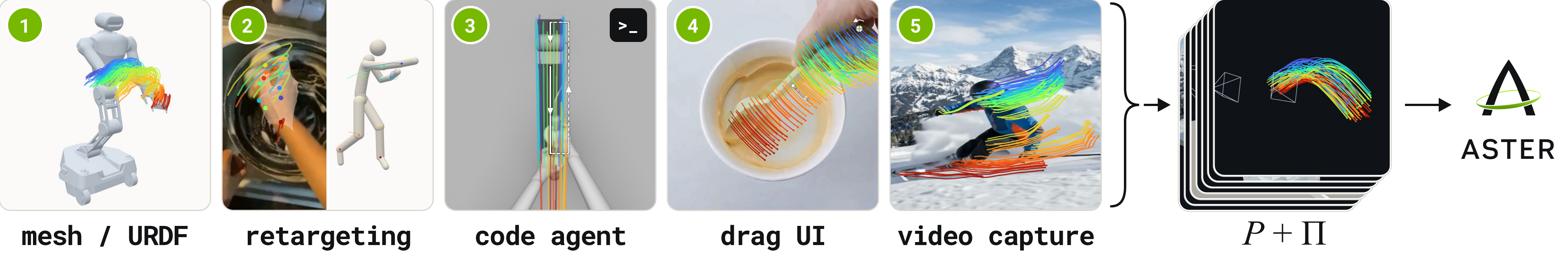}
\caption{\textbf{Multiple ways to state an interaction, one action.} A mover's motion can come from a robot model and its kinematics (1), a human hand or body retargeted to a robot (2), a program written by a code agent (3), points dragged in an interactive tool (4), or tracks lifted from a video (5). Every route produces the same input, point motion $P$ and camera geometry $\Pi$ (Appendix~\ref{app:interfaces}).}
\label{fig:interfaces}
\end{figure}

Leveraging this interface, we pretrain an 8B video transformer, initialized from \basemodel{}, across 13 robot, human, and simulated datasets, holding out DROID for zero-shot transfer and adaptation. This setup allows us to systematically analyze interaction pretraining across domains, data mixtures, and compute regimes. Our primary findings:
\begin{itemize}[leftmargin=*,itemsep=1pt,topsep=2pt,parsep=0pt]
    \item \textbf{Interaction pretraining benefits all domains.} Compared to the base backbone, \method{} reduces prediction error across all six source domains—by up to 47.7\% on \geniesim{}—and transfers effectively to DROID upon adaptation (Table~\ref{tab:main}).
    \item \textbf{The model faithfully adheres to the action.} Perturbing mover motion with trajectories from alternative windows increases \method{}'s error by up to 0.098 LPIPS, whereas the unconditioned backbone exhibits negligible sensitivity (Figure~\ref{fig:motion-main}).
    \item \textbf{Non-robot data enhances robot domains.} Pretraining on the full heterogeneous mixture lowers prediction error relative to robot-only pretraining across five of six domains, including robotic benchmarks (Figure~\ref{fig:findings}a).
    \item \textbf{Physical fidelity scales monotonically with compute.} Predictive accuracy improves consistently across all domains throughout a 230-fold expansion in pretraining compute (Figure~\ref{fig:findings}b).
    \item \textbf{Interaction models maintain process validity.} When adapted to painting and laser cutting, \method{} reaches target states in 83\% of rollouts and preserves physical process validity in 73\%, compared to 42\% and 17\% for a text-conditioned baseline (Figure~\ref{fig:ood-main}).
\end{itemize}

In summary, our contributions are: (1) a unified, morphology-agnostic action formulation that specifies the mover while leaving downstream scene dynamics to be predicted; (2) \method{}, an 8B video world simulator that injects dense action conditioning into a pretrained video transformer via a zero-initialized residual architecture; and (3) a systematic empirical study of interaction pretraining across 13 heterogeneous sources and a held-out real-robot benchmark, characterizing cross-domain transfer, data scaling, compute allocation, action adherence, and process fidelity.

\section{Method}\label{sec:method}
\begin{figure}[!t]
\centering
\includegraphics[width=\linewidth]{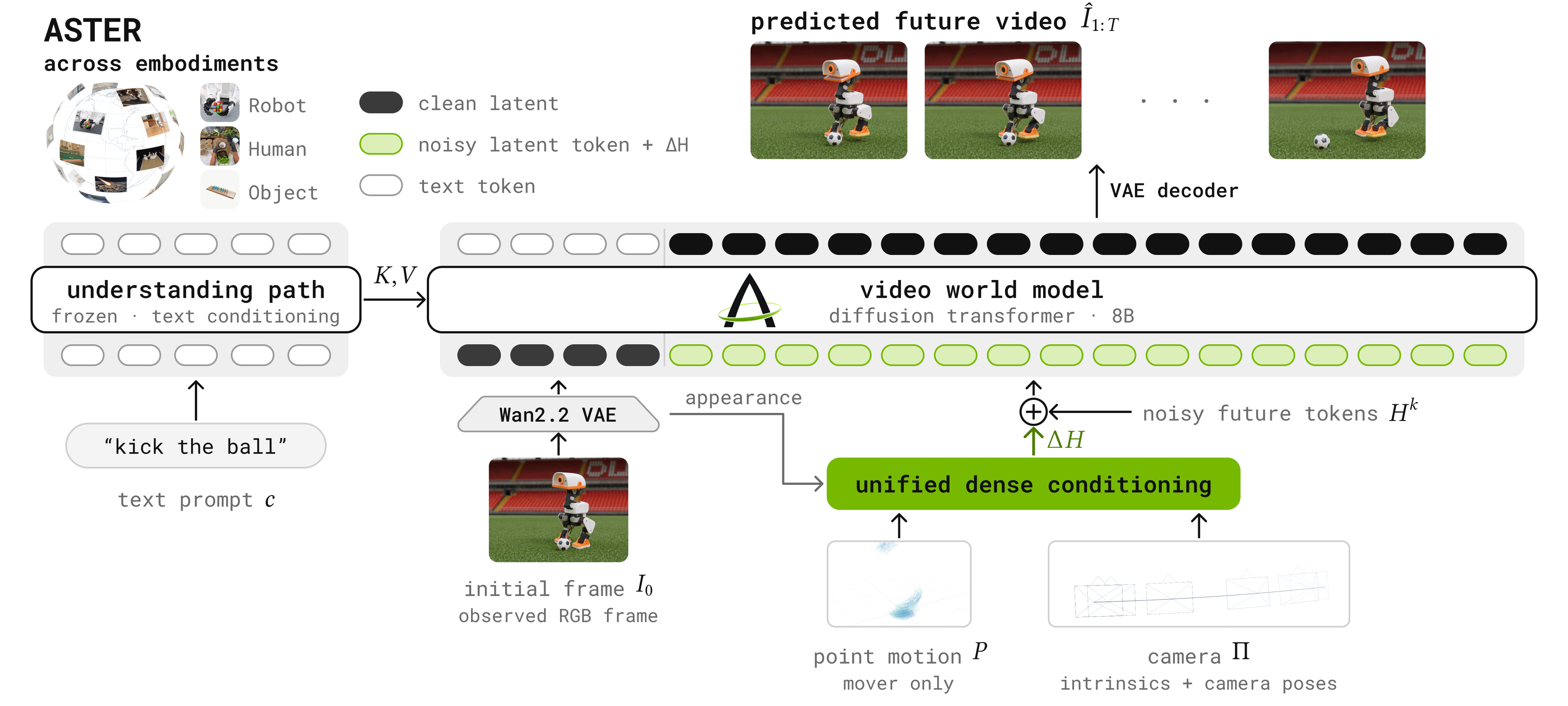}
\caption{\textbf{\method{} architecture.} Initial-frame appearance from $I_0$, mover point motion $P$, and camera geometry $\Pi$ form a dense residual $\Delta H$ on the video-token grid. It is added to the tokens $H^k$ of the noisy future latents, while the initial-frame tokens stay clean. Text $c$ enters through a frozen understanding path. The VAE decodes the denoised latents into the predicted video $\hat I_{1:T}$.}
\label{fig:F02}
\end{figure}
\method{} answers the two questions of Section~\ref{sec:introduction} with an action representation (Section~\ref{sec:query}) and a conditioning pathway (Section~\ref{sec:conditioning-pathway}). One video objective trains both (Section~\ref{sec:training}). Figure~\ref{fig:F02} shows the full model.

\subsection{Action representation}\label{sec:query}
Let $I_0$ be the initial image, $c$ optional text, $P$ the point motion of the mover, and $\Pi$ the camera geometry. \method{} generates the $T$ future frames
\begin{equation}
 \hat I_{1:T}\sim p_\theta(I_{1:T}\mid I_0,c,P,\Pi),
 \label{eq:prediction}
\end{equation}
where $\theta$ denotes the model parameters. The mover is the body whose motion the user controls. The motion $P=\{p_{t,i}\}$ contains the positions of points $i=1,\dots,N_p$ on the mover at frames $t=0,\dots,T$, and $\Pi$ contains the camera intrinsics and poses at each frame for each view $v$. All other scene content, including the motion, deformation, and appearance of the objects the mover contacts, is a prediction target, not an input. The action is thus shareable: every source can describe its mover, and none must specify the scene response.

Each source converts to this representation with the data it already records: forward kinematics for robots, hand and tool tracks for human video, and ground-truth trajectories for simulators. Figure~\ref{fig:interfaces} shows five authoring routes, from robot kinematics to interactive point dragging; all produce $P$ and $\Pi$, so a new input source requires a converter, not a new model. We store $P$ as initial positions and per-interval velocities, divided by one scale $\alpha$ per window so that all sources share units. Uncalibrated sources keep 2D image tracks and receive no camera input. Appendix~\ref{app:temporal} gives the coordinate and temporal conventions.

\subsection{Conditioning pathway}\label{sec:conditioning-pathway}
\begin{wrapfigure}{r}{0.40\linewidth}
\vspace{-12pt}
\centering
\includegraphics[width=\linewidth]{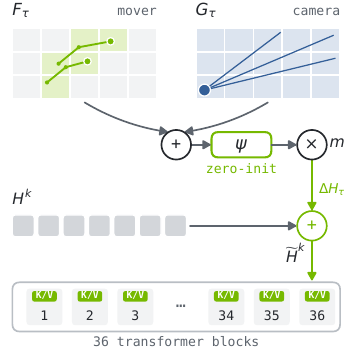}
\vspace{-16pt}
\caption{\textbf{Action injection.} Mover and camera fields are added once to the video tokens through a zero-initialized projection, and every block adapts its key and value projections to read them.}
\label{fig:injection}
\vspace{-10pt}
\end{wrapfigure}
We initialize from the \basemodel{} 8B video diffusion transformer \citep{nvidia2026cosmos3} and keep its Wan2.2 VAE and text-understanding path frozen. The VAE compresses time by a factor of 4, so latent time $\tau=0,\dots,T/4$ corresponds to frame $t=4\tau$. We write $H_0$ for the transformer tokens of the clean initial latents, fixed during denoising, and $H^k_\tau$ for those of the noisy future latents at denoising step $k$ (Section~\ref{sec:training}). Text $c$ supplies attention keys and values through the understanding path.

\paragraph{Appearance transport.}
A trajectory alone does not identify the pixels of the mover. Let $\xi_{\tau,i,v}$ be the projection of $p_{4\tau,i}$ into view $v$ through $\Pi$, in token-grid coordinates. We sample an appearance feature from $H_0$ at the initial location, combine it with the point geometry through an MLP $\phi$, and bilinearly splat the result at each future projected location:
\begin{equation}
\begin{aligned}
 a_{i,v}&=\operatorname{Sample}(H_0,\xi_{0,i,v}),\\
 F_\tau(x)&=\sum_{i,v}b_{\tau,i,v}\,w(x,\xi_{\tau,i,v})\,
                \phi([a_{i,v},g_{\tau,i,v}]).
\end{aligned}
\label{eq:transport}
\end{equation}
Here $x$ is a token-grid location, $w$ is the bilinear weight, and $b_{\tau,i,v}\in\{0,1\}$ is the point-view eligibility, which requires a valid trajectory and valid initial and current projections. The geometry vector $g_{\tau,i,v}$ contains the initial position, the cumulative and per-step displacements, the normalized depth, and $b_{\tau,i,v}$. The appearance feature is sampled once from the clean initial frame and cannot drift with generated content. The field transports features, not rendered pixels; the video model still generates the mover's appearance and the scene response \citep{wang2025ati,chu2025wanmove}.

\paragraph{Camera encoding.}
For each pixel, the camera geometry defines a Pl\"ucker ray $(o\times d,d)$ with camera center $o$ and unit ray direction $d$. A 3D convolution with the compression of the VAE maps these ray fields to features $G_\tau(x)$ on the grid of $F_\tau(x)$ \citep{he2024cameractrl}, so mover and observer motion share one spatiotemporal grid. Appendices~\ref{app:camera} and~\ref{app:motion} give tensor shapes and layer sizes.

\paragraph{Residual fusion.}
The two fields form a residual on the future video tokens (Figure~\ref{fig:injection}):
\begin{equation}
 \Delta H_\tau(x)=m_{\tau,x}\,\psi\!\left(F_\tau(x)+G_\tau(x)\right),
 \qquad \widetilde H^k_\tau(x)=H^k_\tau(x)+\Delta H_\tau(x).
 \label{eq:fusion}
\end{equation}
The mask $m_{\tau,x}\in\{0,1\}$ selects future tokens ($\tau\geq1$) with valid image content. The projection $\psi$ is zero-initialized, so the added pathway initially leaves the pretrained token stream unchanged \citep{zhang2023controlnet}. The residual is added to existing tokens and is not appended as a new sequence, so transformer sequence length does not increase with the number of points.

\paragraph{Conditioning in every block.}
The residual enters once: the conditioned tokens $\widetilde H^k$ enter the first transformer block, and later blocks receive the condition only through attention, so we adapt the generation-side key and value projections in every block, not only in the first and last.

\subsection{Training and generation}\label{sec:training}
All 13 sources share one rectified-flow objective \citep{liu2023rectifiedflow,lipman2023flowmatching}. Let $z$ be the clean future latents and $\epsilon$ Gaussian noise. At denoising step $k$ with noise level $\sigma_k$, the unobserved latents are $z^k=(1-\sigma_k)z+\sigma_k\epsilon$, and the network $u_\theta$ is trained to predict their velocity $\epsilon-z$:
\begin{equation}
 \mathcal L=\lambda\,\mathbb E\!\left[\frac{1}{N}\sum_n M_n
 \left(u_\theta(z^k,\sigma_k;I_0,c,P,\Pi)_n-(\epsilon_n-z_n)\right)^2\right].
 \label{eq:loss}
\end{equation}
Here $n$ indexes latent elements, $N$ is their total number, $M_n\in\{0,1\}$ excludes initial-frame and invalid positions, and $\lambda=10$. No auxiliary motion or segmentation loss is used: the target is the recorded future, so video prediction alone supervises the scene response.

Training has two stages. Stage one updates only the conditioning modules and the generation-side key and value projections in every block, so the new pathway binds actions to video features before the generation branch changes more broadly. Stage two also trains the rest of that branch. Each window is denoised jointly over time, not frame by frame. In multi-view data, we drop the motion input of selected views while those views remain prediction targets, which encourages consistency across views. Adaptation uses the same input format and objective. Appendix~\ref{app:method} gives temporal alignment, masking, optimization, and compute details.

\FloatBarrier

\section{Experiments}\label{sec:experiments}
\suppressfloats[t]

\subsection{Setup}\label{sec:setup}
We evaluate on held-out windows from six source domains: Deform360 \citep{li2026deform360}, MECKA, \behavior{} \citep{li2024behavior}, \yamxdof{}, \geniesim{} \citep{yin2026geniesim3}, and \sgdphysx{}. We also test transfer to DROID \citep{khazatsky2024droid}, which we exclude from pretraining and use only for adaptation with 1\%, 10\%, or 100\% of its data. We compare three initializations of the same architecture, under the same target data and adaptation recipe: \basemodel{}, with no interaction pretraining; \robotonly{}, pretrained on robot data; and \method{}, pretrained on the full mixture. Four external systems, each with its own inputs and training budget, complete the comparison: \wanbaseline{} \citep{alibaba2025wan26}, \wanmove{} \citep{chu2025wanmove}, \ctrlworld{} \citep{guo2025ctrlworld}, and \cosmosbaseline{} \citep{nvidia2025cosmospredict25}. We report LPIPS \citep{zhang2018perceptual} in the main text, and PSNR, SSIM \citep{wang2004ssim}, and uncertainty in Appendix~\ref{app:evaluation}.

\subsection{Predicting scene responses}\label{sec:qualitative}
\begin{figure}[!t]
\centering
\includegraphics[page=1,width=\linewidth]{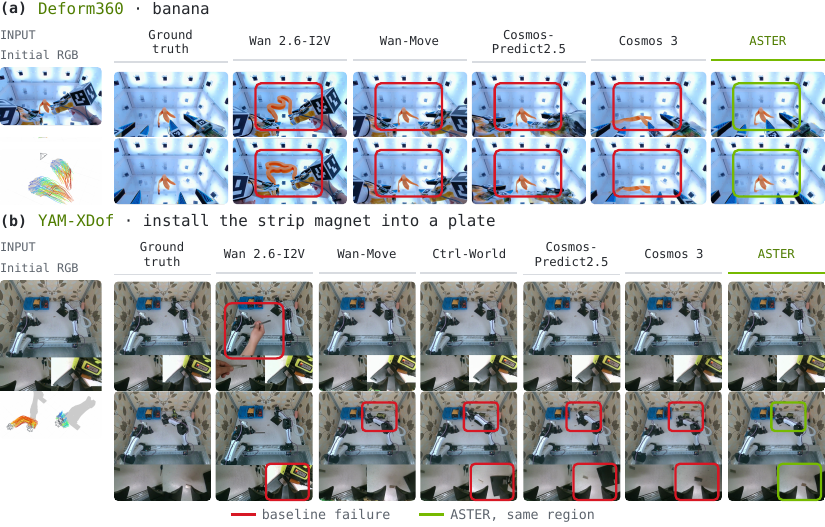}
\caption{\textbf{Cross-domain video prediction.} Initial image and supplied geometry at left; an early and a late moment for ground truth and each system. Red boxes mark representative failures; green boxes mark the same region in the \method{} column, so each row is compared at one place. (a) Deform360: \wanbaseline{} distorts the object into a coil and \basemodel{} merges its two lobes into one band, while \method{} keeps them apart. (b) \yamxdof{}, a robot-arm setting where \ctrlworld{} also applies: \wanbaseline{} replaces the gripper with a human hand. By the last moment the baselines have lost or displaced the magnet strip, in the main and the wrist view alike, while \method{} still carries it. The remaining 11 windows appear in Figures~\ref{fig:qual-robot-01}--\ref{fig:qual-robot-05}.}
\label{fig:main-comparison}
\end{figure}

Figure~\ref{fig:main-comparison} compares \method{} with the baselines on two benchmark windows, at an early and a late moment. On Deform360, \method{} keeps the two lobes of the manipulated object apart, while \basemodel{} merges them into one band and \wanbaseline{} distorts the object into a coil. On \yamxdof{}, the baselines have lost or displaced the magnet strip by the last moment, while \method{} still carries it. The remaining 11 windows are in Appendix~\ref{app:qual-baselines}.

\subsection{Findings}\label{sec:findings}
\paragraph{Finding 1: Interaction pretraining improves prediction in every domain.}\label{sec:benchmark}
\method{} has the lowest error in all eight settings, the six source domains and DROID at two data fractions (Table~\ref{tab:main}). Against \basemodel{}, which shares its architecture, LPIPS falls by 19.3\% on average. The largest reductions are on \geniesim{} (47.7\%, with a 5.44\,dB gain in PSNR), Deform360 (31.3\%), and \yamxdof{} (30.3\%), followed by \behavior{} (20.3\%); the gains on MECKA and \sgdphysx{} are smaller but hold on every metric. The improvement thus covers robot arms, human hands, deformable objects, and simulated scenes, and it extends to DROID, which is held out of pretraining (Finding~5). The external systems, each with its own inputs and training, trail further behind. Figure~\ref{fig:main-comparison} in Section~\ref{sec:qualitative} shows the kind of difference behind these numbers.
\begin{table}[!t]
\centering\small
\caption{\textbf{Prediction error across domains.} LPIPS ($\downarrow$) on held-out windows; DROID is excluded from pretraining and evaluated after adaptation with 10\% or 100\% of its data; Finding~5 varies the adaptation budget. External systems use their own inputs and are not compute-matched; \wanbaseline{} and \wanmove{} are used without adaptation, and \ctrlworld{} is a robot world model evaluated only on the robot-arm settings. \basemodel{} shares the architecture of \method{}, so the last two columns isolate interaction pretraining. Shading and bold mark the best system in each row, underline the second best. Mean PSNR and SSIM are in Appendix Table~\ref{tab:T01}.}
\label{tab:main}
\setlength{\tabcolsep}{5pt}
\begin{tabular}{lcccc|cc}
\toprule
& \multicolumn{4}{c|}{External systems} & \multicolumn{2}{c}{Same backbone} \\
\cmidrule(lr){2-5}\cmidrule(lr){6-7}
Setting & \wanbaseline{} & \wanmove{} & \ctrlworld{} & \cosmosbaseline{} & \basemodel{} & \method{} \\
\midrule
Deform360 & 0.513 & 0.416 & -- & 0.374 & \underline{0.277} & \bestcell \textbf{0.191} \\
MECKA & 0.725 & 0.604 & -- & 0.503 & \underline{0.403} & \bestcell \textbf{0.384} \\
\behavior{} & 0.759 & 0.639 & -- & 0.539 & \underline{0.400} & \bestcell \textbf{0.318} \\
\yamxdof{} & 0.519 & 0.449 & 0.366 & 0.361 & \underline{0.289} & \bestcell \textbf{0.201} \\
\geniesim{} & 0.744 & 0.612 & 0.571 & 0.530 & \underline{0.408} & \bestcell \textbf{0.213} \\
\sgdphysx{} & 0.516 & 0.413 & -- & 0.368 & \underline{0.295} & \bestcell \textbf{0.277} \\
\midrule
DROID (10\%) & 0.524 & 0.456 & 0.427 & 0.367 & \underline{0.316} & \bestcell \textbf{0.302} \\
DROID (100\%) & 0.530 & 0.452 & 0.378 & 0.364 & \underline{0.291} & \bestcell \textbf{0.264} \\
\midrule
\textit{Average} & 0.604 & 0.505 & -- & 0.426 & \underline{0.335} & \bestcell \textbf{0.269} \\
\bottomrule
\end{tabular}
\end{table}

\begin{figure}[!b]
\centering
\includegraphics[width=\linewidth]{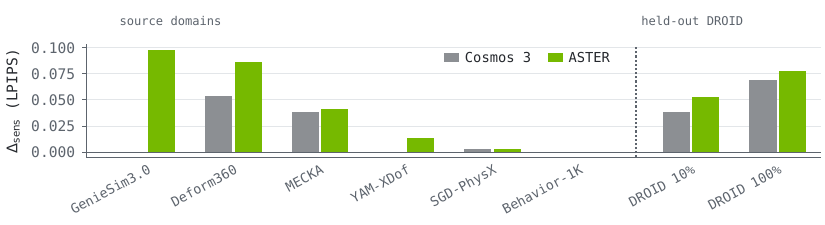}
\caption{\textbf{The pretrained simulator uses the supplied motion.} The rise in LPIPS when we replace the recorded mover motion with motion from another window ($\sensgap$), holding the image and the camera fixed. A larger rise means stronger reliance on the motion. \basemodel{} stays near zero on \geniesim{}, \yamxdof{}, and \behavior{}, while \method{} responds strongly on \geniesim{}, Deform360, and held-out DROID. Neither model responds on \behavior{}, whose base motion enters through the camera input, or on \sgdphysx{}. Zero-motion results and absolute errors are in Appendix Figure~\ref{fig:F06}.}
\label{fig:motion-main}
\end{figure}

\paragraph{Finding 2: The pretrained model uses the supplied motion.}\label{sec:utility}
A low error does not show that a model uses its action. On the shorter-budget checkpoints of Finding~3, we therefore keep the initial image and the camera fixed, replace the recorded motion with motion from another window, and measure how much the error rises (Figure~\ref{fig:motion-main}). The rise is near zero for \basemodel{} on \geniesim{} but 0.098 LPIPS for \method{}, and removing the motion altogether raises the error of \method{} by 0.040. The rise is also large on Deform360, where the gap grows from 0.054 for \basemodel{} to 0.086, and on held-out DROID; it is smaller but still positive on \yamxdof{}, where \basemodel{} barely changes. On \behavior{}, the only domain with a mobile base, neither model responds, since the base motion reaches the model through the camera input, which this test holds fixed (Appendix~\ref{app:utility}). Interaction pretraining thus teaches the model to rely on the motion, not only to produce better-looking video.

\begin{figure}[!t]
\centering
\includegraphics[width=\linewidth]{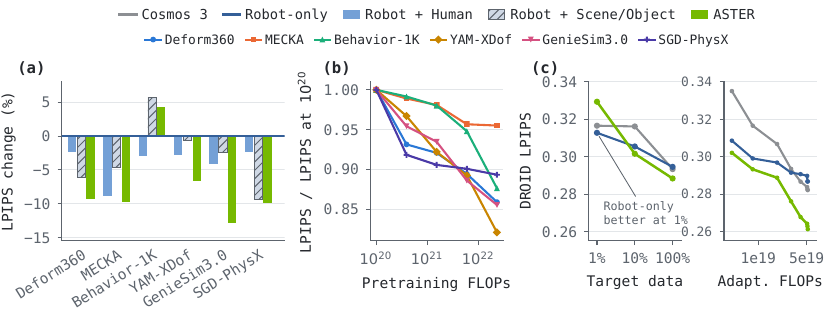}
\caption{\textbf{Interaction pretraining scales with data breadth and compute, and transfers.} (a) LPIPS change relative to \robotonly{} pretraining (the zero line) for the three broader mixtures, from the fixed-budget source-composition study (Appendix~\ref{app:source-results}); the full mixture improves on robot-only pretraining in five of the six source domains (\behavior{} excepted), by up to 12.8\% on \geniesim{}. (b) LPIPS of \method{} relative to its value at $10^{20}$ FLOPs, over from $1\times10^{20}$ to $2.3\times10^{22}$ pretraining FLOPs, a 230-fold range; all six domains improve at every step. (c) DROID, excluded from pretraining: left, fixed-budget adaptation with 1, 10, and 100\% of the target data; right, full-data adaptation versus adaptation compute. Robot-only pretraining is the better start at 1\%; \method{} leads from 10\% and at every adaptation budget.}
\label{fig:findings}
\end{figure}

\paragraph{Finding 3: Non-robot data helps robot domains.}\label{sec:composition}
We pretrain four models with the same shorter budget: robot data only, robot plus human data, robot plus scene and object data, and the full mixture (Figure~\ref{fig:findings}a). The full mixture beats \robotonly{} pretraining in five of six domains, including the robot domains \geniesim{} (12.8\% lower LPIPS) and \yamxdof{} (6.6\%), as well as \sgdphysx{} (9.9\%), MECKA (9.8\%), and Deform360 (9.3\%); \behavior{} is the exception. Each source helps most in the domain it resembles: human data on MECKA, where LPIPS falls from 0.433 to 0.395, and scene and object data on \sgdphysx{}, while robot plus human data is the strongest of the four programs on \behavior{}. The sources thus cover different domains rather than adding the same gain everywhere. Experience that no robot generated still makes a better robot simulator.

\paragraph{Finding 4: Prediction improves steadily with pretraining compute.}\label{sec:pretraining}\label{sec:scaling}
Along the main pretraining run, every domain improves on every metric at each of five checkpoints, from $1\times10^{20}$ to $2.3\times10^{22}$ pretraining FLOPs, a 230-fold range (Figure~\ref{fig:findings}b). At the largest budget, held-out rectified-flow loss falls to 0.78--0.89 of its value at the first checkpoint and LPIPS to 0.82--0.96, and PSNR rises by 0.27\,dB on \sgdphysx{} to 2.63\,dB on \yamxdof{}. Gains are largest on \yamxdof{} and \geniesim{}, while MECKA improves more gradually.

\paragraph{Finding 5: The benefit transfers to a held-out robot dataset.}\label{sec:transfer}
DROID, a robot dataset, never appears in pretraining. Under a fixed adaptation budget, \method{} adapts to the lowest error with 10\% or 100\% of its data: 0.302 LPIPS at 10\%, against 0.316 for \basemodel{} and 0.306 for \robotonly{} pretraining, and 0.288 at 100\%, against 0.293 and 0.295 (Figure~\ref{fig:findings}c). With only 1\%, \robotonly{} pretraining is the better start: a narrow prior helps when target data is scarce, and the broad prior wins once there is enough to adapt to. With full data and longer adaptation, \method{} stays ahead at every adaptation budget and ends at 0.261 LPIPS, against 0.282 for \basemodel{} and 0.287 for \robotonly{} pretraining. With the robot's native actions in place of point motion, \method{} initialization still lowers LPIPS from 0.319 to 0.311 (Appendix~\ref{app:ablations}).

\begin{figure}[!t]
\centering
\includegraphics[page=1,width=\linewidth]{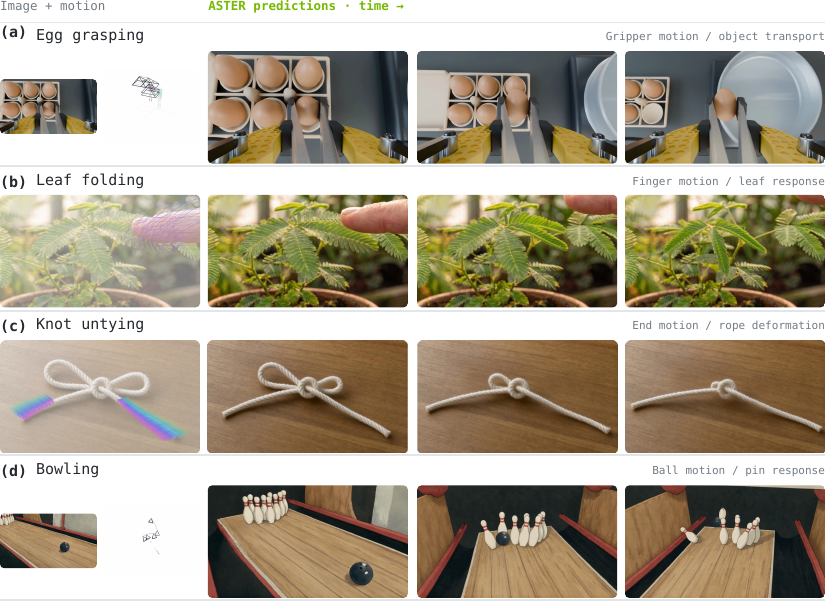}
\caption{\textbf{Predicting the scene response to a moving body.} Four examples after task-focused post-training. Left: the initial image and the supplied motion, shown separately or projected onto the image. Right: three ordered prediction frames from one window per task. The egg, leaves, rope, and pins are predicted, not supplied. The first row is a wrist-camera view: the camera travels with the gripper, and the supplied camera geometry carries that motion. Appendix~\ref{app:qualitative} holds the full galleries.}
\label{fig:capabilities}
\end{figure}

\paragraph{Task-focused post-training.}
Figure~\ref{fig:capabilities} shows predictions after task-focused post-training. Only the mover's motion is given: the model must produce the egg that is carried, the leaves that fold, the rope that unties, and the pins that scatter. The post-training clips come from Blender simulations and from captured videos converted to the same action (Appendix~\ref{app:interfaces}). Finding~6 measures how reliably such interactions are carried out.

\begin{figure}[!t]
\centering
\includegraphics[page=1,width=0.90\linewidth]{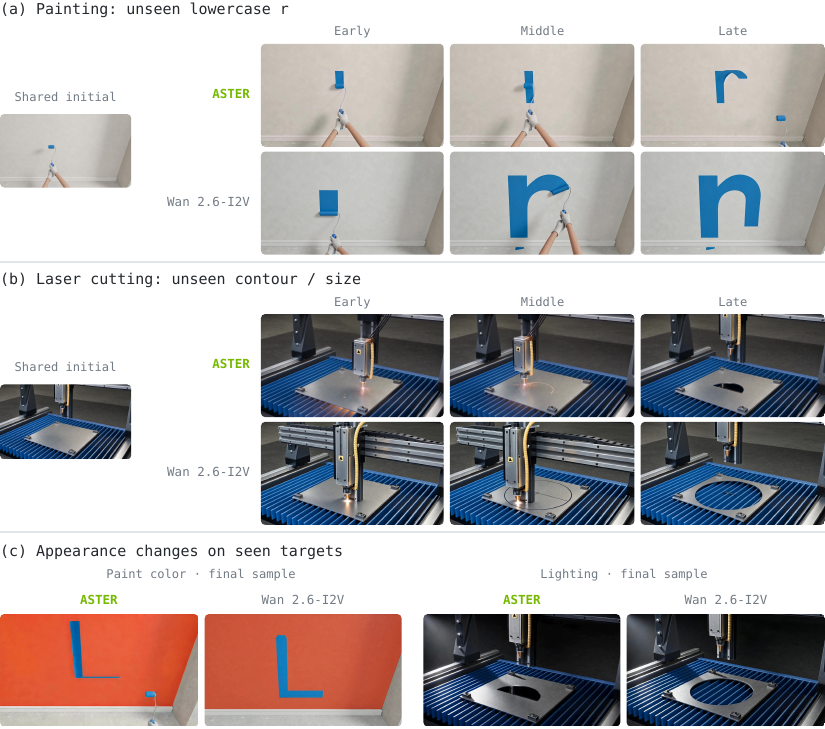}
\caption{\textbf{Specified painting and laser-cutting interactions.} For each task, both models start from the same image and task text; \method{} also receives the point flow and the camera. The process rows show unseen targets, and the bottom strip shows appearance changes on seen targets. The comparison asks whether the generated marks follow the tool motion, not only whether the final frame resembles the requested shape.}
\label{fig:ood-main}
\end{figure}

\paragraph{Finding 6: Specified interactions follow the specified process.}\label{sec:ood}
We adapt \method{} to painting letters and laser-cutting shapes, and give \wanbaseline{} the same initial frame with a text naming the target, position, and size (Figure~\ref{fig:ood-main}). Each task is tested on seen targets, on unseen targets formed by a letter-case change or a new contour or size, and under appearance changes, with eight videos per task and condition. Two authors score every video blind, once for the final result and once for how it forms. \method{} reaches the target in 83\% of cases and passes the process check in 73\%; the text-conditioned model reaches 42\% and 17\%. Most of its correct results come from an invalid process: in 12 of 20, marks appear before the tool arrives or strokes advance discontinuously. The gap holds on unseen targets, where \method{} reaches 12 of 16 targets and the text-conditioned model 4 of 16, and \method{} keeps 13 of 16 on both judgments when only the appearance of the scene changes.

\paragraph{Design choices.}\label{sec:design}
Motion and camera carry complementary information: combining them gives the lowest error on both DROID (1\%) and MECKA, with 0.317 LPIPS on DROID against 0.331 and 0.366 for either signal alone. Training the full generation branch beats the stage-one scope of Section~\ref{sec:training} in 9 of 10 settings (Appendix~\ref{app:ablations}).

\section{Related work}\label{sec:related}
\paragraph{Action-conditioned world models.}
World models learn action-dependent dynamics for planning and control \citep{ha2018worldmodels,hafner2019planet,hafner2023dreamerv3}. Video-based models extend prediction to visual environments and interactive simulation \citep{yang2024unisim,bruce2024genie,ball2025genie3}, drawing on pretrained video generators \citep{cosmos2025,nvidia2026cosmos3}. Robot-conditioned predictors use joint or end-effector actions \citep{zhu2024irasim,guo2025ctrlworld,zhu2025uwm}. Human-centric models condition on hand or body poses \citep{bai2025peva}, and \basemodel{} maps robot and human actions into a shared pose space \citep{nvidia2026cosmos3}. Counterfactual prediction and structured representations provide other ways to study scene dynamics \citep{venkatesh2024cwm,kotar2025psi}. Text- and image-conditioned video models \citep{alibaba2025wan26,nvidia2025cosmospredict25} can be trained on any of these sources but specify interactions only coarsely. Our focus is joint pretraining from interaction sources that do not share an embodiment.

\paragraph{Motion and camera representations.}
Rendered embodiments and masks connect robot actions to image generation \citep{chen2026bridgev2w,li2025mask2iv,alzayer2026masked}. Action flows and 3D point tracks make this connection less dependent on embodiment \citep{li2026hydra,huang2026pointworld}. Trajectory-guided generation and editing use prescribed paths to control video \citep{geng2025motionprompting,wang2025ati,chu2025wanmove,lee2025editbytrack}, while camera models encode viewpoint through ray geometry \citep{he2024cameractrl,gu2026worldcraft}. Interfaces defined around an acting embodiment render, mask, or track that body, presuming a known agent is acting. \method{} specifies whichever body is moving, whether a gripper, a hand, a tool, or an object, and treats the camera as part of the action; this allows human and object-only experience to enter pretraining alongside robot data.

\paragraph{Scaling interaction experience.}
Scaling studies examine the effects of compute and data allocation in language and diffusion models \citep{kaplan2020scaling,hoffmann2022chinchilla,liang2024ditscaling,yin2025videoscaling,chickering2026abra,ge2026chimera}. Human videos, simulation, and data editing expand the experience available to embodied models \citep{lepert2025shadow,lepert2025phantom,lepert2025masquerade,jang2025dreamgen,tian2025cloth,gao2026dreamdojo}. We study how interaction pretraining scales with compute and source composition, and how it transfers to DROID outside the pretraining mixture.

\section{Discussion and limitations}\label{sec:discussion}
Specifying only the mover turns robot logs, human videos, and simulators into one training set for a video world simulator. Gains appear in every domain, non-robot data improves robot domains, and prediction keeps improving with compute, which suggests that interaction experience from different sources can be pooled rather than kept apart. Because the action only describes the mover, any tool that produces point motion, from a robot model to a video tracker, becomes both a source of training data and a way to query the simulator (Figure~\ref{fig:interfaces}).

\paragraph{Scope and next steps.}
This work studies the interface and how pretraining through it scales, so we left several standard steps toward deployment for future work. Sampling is bidirectional and multi-step; causal training, self forcing, and distillation \citep{chen2024diffusionforcing,huang2025selfforcing,yin2025causvid} would make the simulator fast enough for closed-loop uses such as policy evaluation. Visual quality is inherited from the backbone and some artifacts remain (Appendix~\ref{app:ood-misregistration}); we trained one backbone, without preference or reinforcement post-training, and the interface leaves both open. Finally, the action is kinematic: it states where the mover goes, not how hard it pushes, and the model learns only consequences that are visible. Richer text descriptions or physical annotations, carried through the existing text pathway, are a natural way to add such knowledge. Appendix~\ref{app:limitations} discusses these directions.

\section{Conclusion}\label{sec:conclusion}
We presented \method{}, a video world simulator that learns from robot, human, and simulated interaction through one shared action: the motion of the mover, together with the camera. We hope this makes pooled interaction experience, rather than one robot's logs, the default starting point for video world simulators.

\FloatBarrier
\subsection*{Acknowledgments}
We thank Delin Qu for help with experiments, and Tavish Chen, Yihuai Gao, Yihong Sun, Tao Sun, Haoquan Fang, Ishika Singh, Austin Patel, Min Shi, Xin Kong, Wei-Cheng Tseng, Haotian Zhang, Jingyi Jin, Qing Miao, and Sophia Huang for helpful discussions and support. We also thank the other members of the NVIDIA Cosmos team, and all the anonymous participants who contributed to the human evaluation.

\begingroup
\setcitestyle{numbers}
\bibliographystyle{plainnat}
\bibliography{bib/references,bib/posttraining,bib/evaluation}
\endgroup

\clearpage
\appendix
\section{Method implementation details}\label{app:method}
This appendix expands the method in Section~\ref{sec:method}, using the notation in Figure~\ref{fig:F02}. The inputs are initial RGB $I_0$, optional text $c$, mover point motion $P$, and camera geometry $\Pi$; the output is $\hat I_{1:T}$. Index $t$ denotes RGB time, $\tau$ latent video time, $k$ a denoising step, $i$ a mover point, and $v$ a camera view. Thus $P$ describes physical point trajectories, while $z^k$ and $H^k$ describe video latents and their transformer tokens. The frozen understanding path supplies the attention keys and values labeled $K,V$ in the figure.

\subsection{Windows, coordinates, and temporal alignment}\label{app:temporal}
Each training window contains $I_{0:T}$: $T+1$ RGB frames, $T$ motion intervals, and $T+1$ timestamps. We write $P=\{p_{t,i}\}$ for the mover trajectories. The stored representation contains initial positions $P_0\in\mathbb R^{N_p\times3}$ and interval velocities $\dot P\in\mathbb R^{T\times N_p\times3}$, where $N_p$ is the number of points. Additional fields record validity, entity identity, camera poses and intrinsics, and point-view associations. Point count and camera availability depend on the source. Text uses only information available at the initial frame.

For metric positions $x_{t,i}$ and a positive source scale $\alpha$, the normalized quantities are
\begin{equation}
 p_{0,i}=x_{0,i}/\alpha,
 \qquad \dot p_{t,i}=\frac{x_{t+1,i}-x_{t,i}}{\alpha\Delta t_t}.
\end{equation}
The recorded time intervals recover the point positions:
\begin{equation}
 p_{t,i}=p_{0,i}+\sum_{j=0}^{t-1}\dot p_{j,i}\,\Delta t_j.
 \label{eq:integration}
\end{equation}
The default scale is the median eligible positive depth at the initial frame; a source-provided scale takes precedence. Camera translations use the same scale, while rotations remain unchanged. Zero and shuffled motion conditions in Appendix~\ref{app:utility} retain the original reference frame and normalization.

Reference frames may be camera-relative, rig-local, or source-defined. This accommodates robot kinematics, human pose, simulation state, and visual tracks without assuming equal geometric fidelity. In particular, Stereo4D \citep{jin2025stereo4d} supplies image-plane tracks without calibrated ray conditioning; these tracks are not treated as metric 3D trajectories. Positions and camera translations share one normalization scale. Image-plane tracks stay 2D when calibrated geometry is unavailable, and uncalibrated views receive zero raw camera-ray inputs. In multi-view data, each point contributes only where it has a valid projection and a supported point-view association.

The frozen Wan2.2 video VAE has 48 latent channels, temporal compression by 4, and spatial compression by 16. Latent time $\tau$ corresponds to RGB frame $r_\tau=4\tau$, giving $T/4+1$ latent positions. The future-video latents $z^k_{1:T}$ contain the remaining $T/4$ positions; their subscript refers to the RGB interval. The motion encoder uses cumulative displacement $\delta^{\mathrm{cum}}_{\tau,i}=p_{r_\tau,i}-p_{0,i}$ and adjacent latent-time displacement $\delta^{\mathrm{step}}_{\tau,i}=p_{r_\tau,i}-p_{r_{\tau-1},i}$, with $\delta^{\mathrm{step}}_{0,i}=0$. Both are computed after timestamp-based integration.

\subsection{Point projection and camera encoding}\label{app:camera}
Camera geometry $\Pi$ contains intrinsics and poses over time. Each pose stores translation and the first two rotation columns. We orthogonalize these columns and take their cross product to recover the third. For camera-to-reference rotation $R$ and camera center $o$, a point projects from
\begin{equation}
 p^C=R^\top(p^{\mathrm{ref}}-o).
\end{equation}
Panel-normalized intrinsics map it into the corresponding view; a panel-to-canvas transform then places it in the multi-view image. Sampling and splatting use canvas coordinates normalized by $(W_{\mathrm{img}}-1,H_{\mathrm{img}}-1)$, where $W_{\mathrm{img}},H_{\mathrm{img}}$ are RGB canvas dimensions. Eligible projections are finite, have positive depth, lie within valid image content, and satisfy point-view ownership. These tests establish projectability, not visibility under occlusion.

For multi-entity wrist views, left and right panels receive points associated with the corresponding entity. Supported head and external views can receive both. These associations restrict the conditioning, not the RGB content visible in each panel.

A normalized camera ray has unit direction $d$ and moment $r=o\times d$. The raw camera tensor is $[0,r_x,r_y,r_z,\allowbreak d_x,d_y,d_z]$, with a zero first channel. Uncalibrated views receive zero raw ray tensors. The camera encoder uses a Conv3D kernel and stride of $(4,16,16)$ with temporal padding 3, followed by latent-grid patchification, a hidden-dimension projection, and a learned modality embedding. Its output is the camera feature field $G_\tau(x)$ in Equation~\ref{eq:fusion}.

\subsection{Appearance sampling and motion splatting}\label{app:motion}
Spatial latent patches are $2\times2$ with hidden dimension $D=4096$, yielding a $(T/4+1)\times H_{\mathrm{img}}/32\times W_{\mathrm{img}}/32$ token grid for compatible image sizes. Equation~\ref{eq:transport} samples appearance $a_{i,v}$ from the initial-frame token grid $H_0$ and splats encoded point features at projected location $\xi_{\tau,i,v}$. Eligibility $b_{\tau,i,v}$ requires a valid initial appearance sample, a valid trajectory, and a supported point-view association, in addition to the projection tests above. A point-view pair that becomes projectable only later does not acquire a new initial descriptor.

The geometric feature vector is
\begin{equation}
 g_{\tau,i,v}=[p_{0,i},\delta^{\mathrm{cum}}_{\tau,i},\delta^{\mathrm{step}}_{\tau,i},\hat\zeta_{\tau,i,v},b_{\tau,i,v}],
\end{equation}
where $\hat\zeta$ is projected depth divided by the maximum eligible depth in the conditioning call, with a safeguard against division by zero. Concatenating $g$ with appearance gives the $D+11$ input to $\phi$. A two-layer MLP maps $D+11$ to 256, applies SiLU, and maps to $D$. Invalid contributions are zeroed before four-neighbor bilinear splatting. Contributions are summed, not normalized by point count or accumulated weight.

Motion features $F$ and camera features $G$ are added and projected by $\psi$, whose weights and bias are zero-initialized. The resulting $\Delta H$ is added to future, valid-content video tokens before the transformer. This is a residual in token space, not an addition to raw VAE latents or a separate point-token sequence. Transformer sequence length therefore stays fixed as point count changes; point encoding and splatting still scale with point count.

\subsection{Validity, noising, and loss}\label{app:loss}
A trajectory remains valid only if its initial point and all preceding motion intervals are valid. Content validity is conservatively pooled through the VAE and transformer grids: only fully valid pooled cells remain eligible. Invalid tokens remain in the sequence but receive no conditioning residual and contribute no loss.

Observation masking and content validity have different roles. Only initial-frame latents remain clean. All unobserved latents, including invalid or padded positions, are noised during training and initialized from Gaussian noise at inference. The residual mask $m_{\tau,x}$ in Equation~\ref{eq:fusion} operates on transformer tokens; the loss mask $M_n$ in Equation~\ref{eq:loss} operates on latent elements. Both exclude observed and invalid-content positions at their respective resolutions.

At noise level $\sigma_k$, each unobserved latent follows $z^k=(1-\sigma_k)z+\sigma_k\epsilon$, with target velocity $\epsilon-z$. The superscript $k$ labels the denoising state; $\sigma_k$ is its noise level, not a video timestamp. The expectation in Equation~\ref{eq:loss} is over training windows from the source mixture, noise levels, and Gaussian noise. We use uniform noise-level weighting and a global multiplier $\lambda=10$. The denominator $N$ is the full reduced tensor extent, not the number of active elements. Text $c$ enters through the frozen understanding path; point motion $P$ and camera geometry $\Pi$ enter through $\Delta H$. The predicted velocity is in video-latent space, not physical point space. No trajectory, camera-pose, or segmentation loss is added.

\subsection{Optimization and multi-view training}\label{app:scope}
Restricted optimization updates the motion encoder, output projection, camera branch, and generation-side key/value projections in all 36 blocks of the backbone, rather than only the first and last blocks. The action residual itself still enters once, before the first block; no per-block condition is added. Expanded optimization additionally updates the broader generation branch, diffusion-time embedding, and latent input/output projections. Staged joint optimization begins with the restricted scope and then expands. Both scopes update pretrained generation parameters; the VAE and text-understanding path remain frozen.

During multi-view training, selected views may have their point-flow condition dropped while all views remain prediction targets, encouraging consistency across views with and without direct motion input. For \yamxdof{}, only the two wrist cameras supply point-flow and camera-pose conditioning; wrist and third-camera views are predicted jointly. Each video segment is generated with bidirectional temporal denoising, rather than frame-by-frame autoregression.

The main interaction-pretraining run uses 128 GB300 nodes for 40,000 steps and 77,056.0 GPU-hours. This hardware accounting is separate from the model-FLOP budgets used in the experiments. Adaptation keeps the same motion-and-camera input; its data construction is described in Appendix~\ref{app:posttraining-data}.

\section{Producing the action}\label{app:interfaces}
\begin{figure}[t]
\centering
\includegraphics[width=\linewidth]{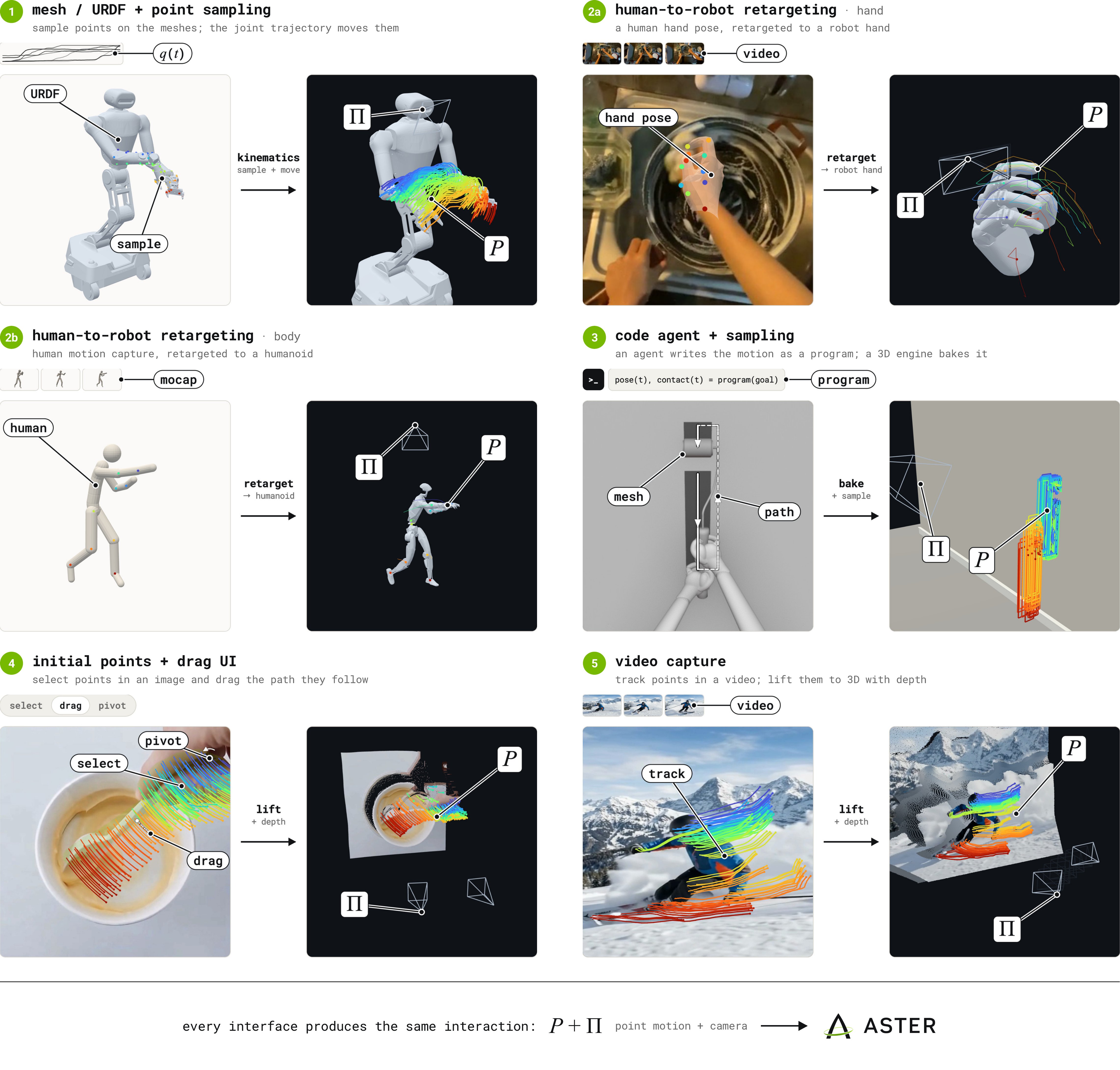}
\caption{\textbf{Five routes to the same action.} Each panel shows an input (left) and the point motion and camera it yields (right); the arrow names the conversion step. All routes produce point motion $P$ and camera geometry $\Pi$, the only interaction input \method{} receives.}
\label{fig:interfaces-full}
\end{figure}

\method{} consumes one input format: mover point motion $P$ and camera geometry $\Pi$ (Section~\ref{sec:query}). Figure~\ref{fig:interfaces-full} shows five routes that produce it. Each route only describes how the mover moves; none describes the scene response, which remains the model's prediction. Routes (1), (3), and (5) produce the data used in this paper; routes (2) and (4) show how other inputs reach the same format.

\paragraph{(1) Robot model.}
The input is a mesh or URDF together with a joint trajectory. We sample points on the robot surface and move them by forward kinematics, which also fixes the camera from the known rig. The output is point motion on the end effector and its camera poses. Robot sources in the pretraining mixture are converted this way (Appendix~\ref{app:temporal}).

\paragraph{(2) Retargeting.}
The input is a human hand pose or a full-body motion capture sequence. For hands, we retarget 21 tracked keypoints to an Ability Hand with dex-retargeting \citep{qin2023anyteleop}, and fit MANO \citep{MANO:SIGGRAPHASIA:2017} to the same keypoints only to draw the human hand. For bodies, we retarget motion capture to a Unitree G1 with GMR \citep{joao2025gmr}. Points are then sampled on the retargeted robot, giving point motion in the robot's frame with the recorded camera.

\paragraph{(3) Code agent.}
The input is a task specification. An offline code-generation agent writes the motion as a program, a 3D engine executes it, and points are sampled on the moving tool. The output is a frozen trajectory and camera, verified before any video is generated. Points are sampled on the mover's mesh and followed through the simulation, so no tracking is involved. This route produced the interactions in the specified-task study (Appendix~\ref{app:interactive}) and the simulated clips in the post-training data.

\paragraph{(4) Interactive tool.}
The input is a single image. A user selects points on the image, drags the path they should follow, and optionally sets a pivot; monocular depth lifts the dragged paths to three dimensions. The output is point motion with an assumed camera.

\paragraph{(5) Video capture.}\label{app:posttraining-data}
The input is an ordinary video. To support task-focused post-training, we recover $P$ and $\Pi$ from captured footage. A vision-language model identifies the object or body part driving the interaction, and SAM~3.1 extracts its masks \citep{carion2025sam3,sam2026release31}. VGGT-$\Omega$ estimates camera poses, intrinsics, and depth \citep{wang2026vggtomega}. The camera geometry defines Pl\"ucker rays; AllTracker provides two-dimensional tracks restricted to the selected mover \citep{harley2025alltracker}, which we lift with depth and camera geometry to obtain three-dimensional point flow. This route produced the captured half of the post-training data shown in Section~\ref{sec:qualitative}; the simulated half comes from route (3).

\FloatBarrier

\section{Pretraining data}\label{app:data}
\subsection{Mixture composition}\label{app:data-mixture}
The Full pretraining mixture combines 13 real and simulated sources of robot, human, and object- and scene-centric experience (Figure~\ref{fig:dataset_atlas}). Sources built on published datasets or simulators are Deform360 \citep{li2026deform360}, Stereo4D \citep{jin2025stereo4d}, \behavior{} \citep{li2024behavior}, Syn4D \citep{jiang2026syn4d}, MolmoSpaces \citep{kim2026molmospaces}, \geniesim{} \citep{yin2026geniesim3}, and Dynamic Replica \citep{karaev2023dynamicstereo}. The mixture's sampling weights allocate 64.8\% to real and 35.2\% to simulated data, and 68.1\%, 20.0\%, and 11.9\% to the robot, human, and object lanes. The largest sources are MECKA and \yamxdof{} (20.0\% each), AgiWorld (18.0\%), and SGD-Internal (16.9\%). These are configured sampling probabilities. Separate specialization data and the DROID \citep{khazatsky2024droid} and PointWorld \citep{huang2026pointworld} adaptation pools are excluded from pretraining.

\subsection{Corpus coverage and task profiles}\label{app:data-coverage}
\begin{figure}[!t]
\centering
\includegraphics[width=\linewidth]{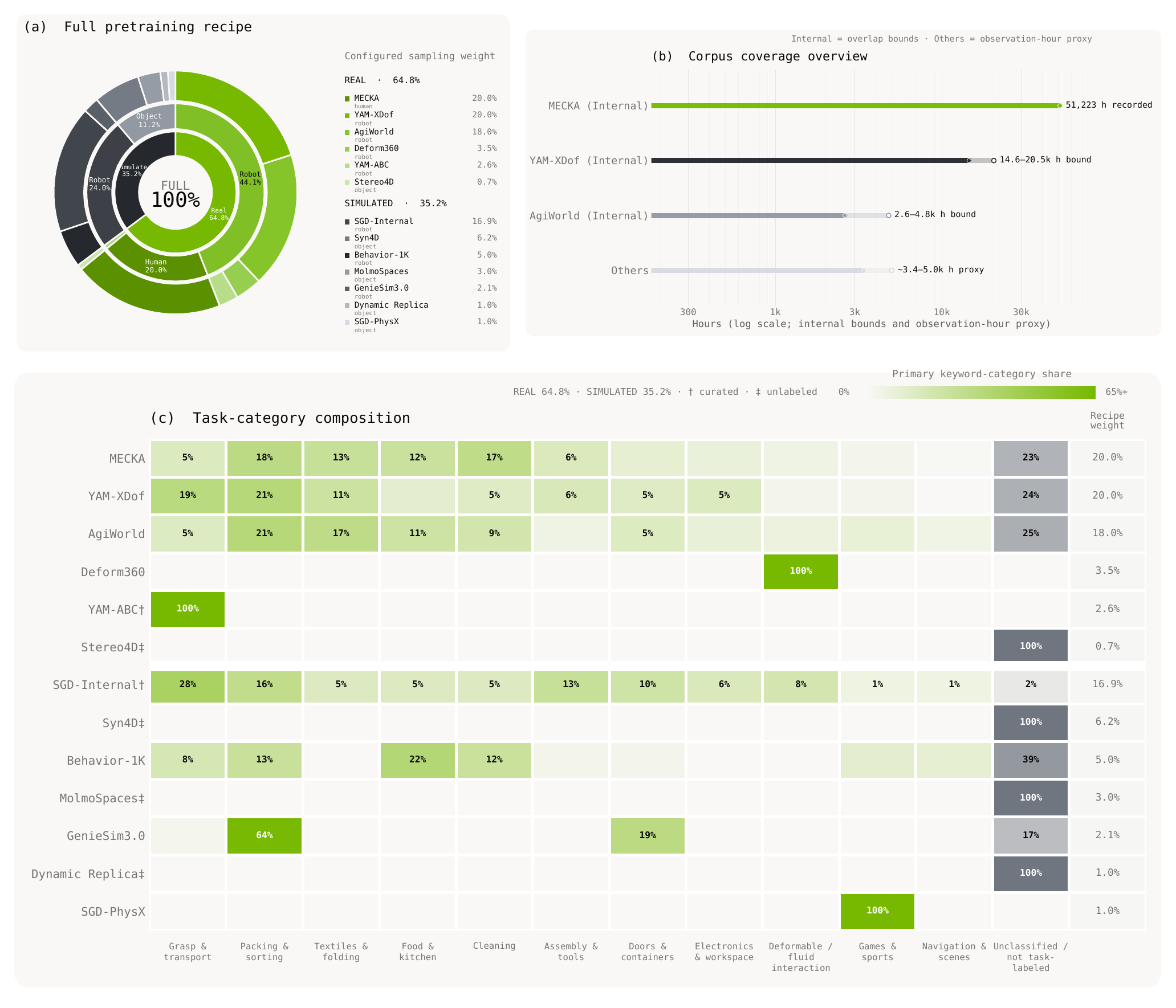}
\caption{Composition and coverage of the Full pretraining corpus. (a) Configured sampling probabilities by origin, robot/human/object lane, and source. (b) Corpus coverage, not mixture weights. MECKA shows recorded non-deduplicated scene-clock hours; \yamxdof{} and AgiWorld show overlap-unresolved delivery/cohort union bounds (lower: largest delivery/cohort; upper: sum before overlap resolution). Others is a project-provided 3.4--5.0k observation-hour proxy, not audited scene-clock time. (c) Row-normalized task-category profiles, with configured weights in the final column. Percentages are rounded. Profiles are metadata/keyword-derived unless marked: $\dagger$ denotes fixed project-curated profiles, not measured task distributions (\yamabc{} and SGD-Internal), and $\ddagger$ denotes sources without task labels, assigned to Unclassified / not task-labeled.}
\label{fig:dataset_atlas}
\end{figure}

Figure~\ref{fig:dataset_atlas} also summarizes corpus coverage and task profiles. Both describe the available sources. Coverage is estimated from source metadata, overlap bounds, and an observation-hour proxy, and task profiles come from source annotations and curated mappings. Appendix~\ref{app:source-results} tests how source composition affects prediction and transfer.

\FloatBarrier

\section{Evaluation details and complete results}\label{app:evaluation}
This appendix gives the evaluation setup and metric definitions, the complete results summarized in Section~\ref{sec:experiments}, and the supporting studies that the main text only mentions.

\subsection{Evaluation data and compared models}\label{app:setup}
\paragraph{Evaluation data.}
We evaluate on held-out windows from six source domains of the Full mixture: Deform360, MECKA, \behavior{}, \yamxdof{}, \geniesim{}, and \sgdphysx{}. Deform360 and \behavior{} follow their dataset and benchmark releases \citep{li2026deform360,li2024behavior}. These windows come from domains included in pretraining but are not training windows. To test transfer, we adapt to DROID \citep{khazatsky2024droid}, which is excluded from pretraining, using 1\%, 10\%, or 100\% of its training data.

\paragraph{Initializations.}
We compare three initializations of the same architecture: \basemodel{} \citep{nvidia2026cosmos3}, the foundation model without interaction pretraining; \robotonly{}, pretrained on robot data alone; and \method{}, pretrained on the Full robot, human, and object mixture. The source-composition study adds \robothuman{} and \robotscene{}; these names denote training-data groups rather than exclusive scene categories. Unless an ablation states otherwise, adaptation uses staged joint optimization (Appendix~\ref{app:scope}). Each study matches target data and adaptation recipe across the initializations it compares.

\subsection{Prediction metrics and uncertainty}\label{app:metrics}
VGG-based LPIPS \citep{zhang2018perceptual} (lower is better), PSNR in dB, and SSIM \citep{wang2004ssim} (both higher is better) compare generated future frames with the matching reference video. The initial conditioning frame and invalid image content are excluded. The pretraining study additionally reports held-out rectified-flow (RF) loss. Prediction and motion-control panels contain 200 valid windows for MECKA, \behavior{}, \yamxdof{}, \sgdphysx{}, and DROID, 91 for Deform360, and 53 for \geniesim{}. Windows and scoring settings are fixed within each progression or conditioning comparison.

Internal tables report window-level SEM where shown. Paired-gap SEM is computed from per-window differences, not by subtracting marginal SEMs. This uncertainty describes the evaluated windows rather than variation across independent training runs. The action-interface study reports means and SEM for both Visual and Native conditioning; marginal SEMs alone do not establish the significance of differences between initializations.

\subsection{Comparison units and compute}\label{app:comparison-units}
Benchmark summaries, source-program evaluations, fixed-budget adaptation, and learning curves are distinct comparisons. We retain the models and budgets evaluated within each study rather than substituting a score from another study. In particular, Table~\ref{tab:TD} uses the final individual observation of the extended DROID curve, not the benchmark summary in Table~\ref{tab:T01}. Evaluations recorded as terminal summaries aggregate their designated final observations; successive checkpoints are not independent training repetitions.

Pretraining FLOPs describe the interaction-pretraining trajectory. Adaptation FLOPs describe additional target training of the predictor and conditioning pathway, not lifetime model cost. The adaptation accounting covers model forward and backward computation and excludes VAE computation, activation recomputation, optimizer updates, communication, and prior training. The maximum budget on the DROID curve is approximately $5.192\times10^{19}$ FLOPs.
\subsection{Complete benchmark}\label{app:benchmark}
Table~\ref{tab:T01} gives the full cross-domain comparison summarized in Table~\ref{tab:main}, with mean LPIPS, PSNR, and SSIM for \basemodel{}, \method{}, and four external video predictors: \wanbaseline{} \citep{alibaba2025wan26}, \wanmove{} \citep{chu2025wanmove}, \cosmosbaseline{} \citep{nvidia2025cosmospredict25,cosmos2025predict25repo}, and \ctrlworld{} \citep{guo2025ctrlworld}. \wanbaseline{} is queried through its public API and \wanmove{} uses its released checkpoint, both without adaptation, while \cosmosbaseline{}, with action conditioning, is adapted to each dataset. \ctrlworld{} is a robot world model built around a robot action space, so we report its benchmark numbers only on the robot-arm datasets (\yamxdof{}, \geniesim{}, and DROID) and leave the deformable, human-hand (MECKA), and object-scene datasets blank. Each system uses its own supported inputs; the comparison with \basemodel{}, which shares the architecture of \method{}, isolates the effect of interaction pretraining.

\begin{table}[p]
\centering
\caption{Cross-domain video prediction (means). Bold: best means; underline: second best. Color highlights \method{}; darker cells mark its best results. Other best means use a lighter fill. DROID percentages denote target data; external systems use their own inputs and adaptation. \ctrlworld{} is a robot world model; we report it only on the robot-arm datasets (\yamxdof{}, \geniesim{}, and DROID); it is omitted from panel (a), and dashes mark the remaining deformable, human-hand, and object-scene datasets, which are not comparable robot-conditioned settings for it.}
\label{tab:T01}
\footnotesize
\setlength{\tabcolsep}{4pt}
\renewcommand{\arraystretch}{1.0}
\par\vspace{2pt}\textbf{(a) Source-domain prediction}\par\vspace{2pt}
\begin{tabularx}{\linewidth}{@{}lY{1}Y{1.2}Y{0.8}Y{1}Y{1.2}Y{0.8}}
\toprule
Predictor & \multicolumn{3}{c}{Deform360} & \multicolumn{3}{c}{MECKA} \\
\cmidrule(lr){2-4}\cmidrule(lr){5-7}
& LPIPS $\downarrow$ & PSNR (dB) $\uparrow$ & SSIM $\uparrow$ & LPIPS $\downarrow$ & PSNR (dB) $\uparrow$ & SSIM $\uparrow$ \\
\midrule
\wanbaseline{} & 0.5132 & 10.971 & 0.5405 & 0.7247 & 11.819 & 0.3486 \\
\wanmove{} & 0.4161 & 12.181 & 0.6291 & 0.6039 & 13.311 & 0.4091 \\
\cosmosbaseline{} & 0.3745 & 12.912 & 0.6528 & 0.5032 & 14.665 & 0.4711 \\
\basemodel{} & \underline{0.2774} & \underline{14.175} & \underline{0.7407} & \underline{0.4026} & \underline{15.828} & \underline{0.5123} \\
\method{} & \bestcell \textbf{0.1906} & \bestcell \textbf{17.017} & \bestcell \textbf{0.7973} & \bestcell \textbf{0.3842} & \bestcell \textbf{16.477} & \bestcell \textbf{0.5322} \\
\bottomrule
\end{tabularx}
\par\vspace{2pt}
\par\vspace{2pt}\textbf{(b) Source-domain prediction}\par\vspace{2pt}
\begin{tabularx}{\linewidth}{@{}lY{1}Y{1.2}Y{0.8}Y{1}Y{1.2}Y{0.8}}
\toprule
Predictor & \multicolumn{3}{c}{\behavior{}} & \multicolumn{3}{c}{\yamxdof{}} \\
\cmidrule(lr){2-4}\cmidrule(lr){5-7}
& LPIPS $\downarrow$ & PSNR (dB) $\uparrow$ & SSIM $\uparrow$ & LPIPS $\downarrow$ & PSNR (dB) $\uparrow$ & SSIM $\uparrow$ \\
\midrule
\wanbaseline{} & 0.7592 & 10.501 & 0.4560 & 0.5195 & 12.719 & 0.5562 \\
\wanmove{} & 0.6394 & 12.082 & 0.5286 & 0.4487 & 13.558 & 0.6113 \\
\cosmosbaseline{} & 0.5395 & 13.767 & 0.6079 & 0.3608 & 15.409 & 0.6822 \\
\ctrlworld{} & \textemdash & \textemdash & \textemdash & 0.3659 & 15.237 & 0.6779 \\
\basemodel{} & \underline{0.3996} & \underline{15.377} & \underline{0.6608} & \underline{0.2886} & \underline{17.207} & \underline{0.7497} \\
\method{} & \bestcell \textbf{0.3184} & \bestcell \textbf{18.224} & \bestcell \textbf{0.7253} & \bestcell \textbf{0.2012} & \bestcell \textbf{21.962} & \bestcell \textbf{0.8208} \\
\bottomrule
\end{tabularx}
\par\vspace{2pt}
\par\vspace{2pt}\textbf{(c) Source-domain prediction}\par\vspace{2pt}
\begin{tabularx}{\linewidth}{@{}lY{1}Y{1.2}Y{0.8}Y{1}Y{1.2}Y{0.8}}
\toprule
Predictor & \multicolumn{3}{c}{\geniesim{}} & \multicolumn{3}{c}{\sgdphysx{}} \\
\cmidrule(lr){2-4}\cmidrule(lr){5-7}
& LPIPS $\downarrow$ & PSNR (dB) $\uparrow$ & SSIM $\uparrow$ & LPIPS $\downarrow$ & PSNR (dB) $\uparrow$ & SSIM $\uparrow$ \\
\midrule
\wanbaseline{} & 0.7442 & 8.651 & 0.4228 & 0.5159 & 14.124 & 0.5369 \\
\wanmove{} & 0.6117 & 10.183 & 0.4841 & 0.4127 & 15.516 & 0.6076 \\
\cosmosbaseline{} & 0.5301 & 11.792 & 0.5395 & 0.3685 & 16.992 & 0.6570 \\
\ctrlworld{} & 0.5709 & 11.743 & 0.5482 & \textemdash & \textemdash & \textemdash \\
\basemodel{} & \underline{0.4078} & \underline{13.323} & \underline{0.5832} & \underline{0.2948} & \underline{18.531} & \underline{0.7065} \\
\method{} & \bestcell \textbf{0.2133} & \bestcell \textbf{18.763} & \bestcell \textbf{0.7842} & \bestcell \textbf{0.2766} & \bestcell \textbf{18.711} & \bestcell \textbf{0.7202} \\
\bottomrule
\end{tabularx}
\par\vspace{2pt}
\par\vspace{2pt}\textbf{(d) DROID transfer}\par\vspace{2pt}
\begin{tabularx}{\linewidth}{@{}lY{1}Y{1.2}Y{0.8}Y{1}Y{1.2}Y{0.8}}
\toprule
Predictor & \multicolumn{3}{c}{DROID (100\%)} & \multicolumn{3}{c}{DROID (10\%)} \\
\cmidrule(lr){2-4}\cmidrule(lr){5-7}
& LPIPS $\downarrow$ & PSNR (dB) $\uparrow$ & SSIM $\uparrow$ & LPIPS $\downarrow$ & PSNR (dB) $\uparrow$ & SSIM $\uparrow$ \\
\midrule
\wanbaseline{} & 0.5297 & 13.681 & 0.5487 & 0.5236 & 13.491 & 0.5461 \\
\wanmove{} & 0.4519 & 14.251 & 0.6105 & 0.4562 & 14.208 & 0.6051 \\
\cosmosbaseline{} & 0.3636 & 16.183 & 0.6797 & 0.3671 & 14.968 & 0.6278 \\
\ctrlworld{} & 0.3781 & 15.919 & 0.6634 & 0.4269 & 14.772 & 0.6217 \\
\basemodel{} & \underline{0.2909} & \underline{17.978} & \underline{0.7393} & \underline{0.3162} & \underline{16.917} & \underline{0.7134} \\
\method{} & \bestcell \textbf{0.2640} & \bestcell \textbf{19.289} & \bestcell \textbf{0.7591} & \bestcell \textbf{0.3016} & \bestcell \textbf{17.337} & \bestcell \textbf{0.7204} \\
\bottomrule
\end{tabularx}
\end{table}

\method{} achieves the lowest LPIPS and the highest PSNR and SSIM in all eight settings. The largest gains over \basemodel{} occur on \geniesim{} and Deform360. On \geniesim{}, LPIPS falls from 0.4078 to 0.2133, a 47.7\% reduction, with a 5.44\,dB PSNR gain; Deform360 falls from 0.2774 to 0.1906, a 31.3\% reduction with a 2.84\,dB PSNR gain; \yamxdof{} falls from 0.2886 to 0.2012 (30.3\%); and \behavior{} from 0.3996 to 0.3184 (20.3\%). Gains on MECKA and \sgdphysx{} are smaller but consistent across all three metrics, so the improvement spans robot manipulation, human hand--object interaction, deformable objects, and simulated scene dynamics.

The gains also extend beyond the pretraining mixture. On DROID with 10\% target data, \method{} lowers LPIPS from 0.3162 to 0.3016; with full target data, the benchmark summary improves from 0.2909 to 0.2640 LPIPS and from 17.978 to 19.289\,dB PSNR. Appendix~\ref{app:droid} examines how this advantage depends on target data and adaptation compute.
\FloatBarrier

\subsection{Motion-conditioning utility}\label{app:utility}
\begin{figure}[htbp]
\centering
\includegraphics[width=\linewidth]{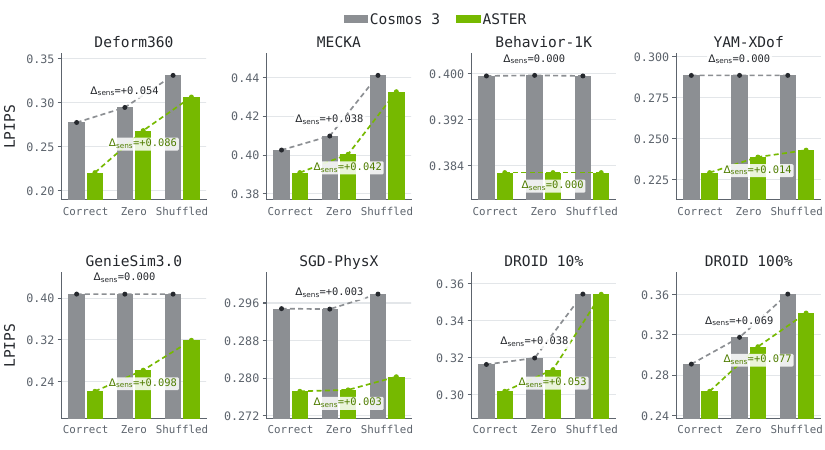}
\caption{Motion-conditioning utility. Reference LPIPS under factual (Correct), zero, and shuffled motion for \basemodel{} and \method{}. Perturbations retain the initial observation and camera. Higher error under a perturbation indicates predictive use of the factual motion; lower factual error measures prediction quality. Dashed lines connect the three conditions and $\sensgap$ is the shuffled-minus-factual gap. The vertical range is zoomed per domain, so the labelled gaps carry the magnitude.}
\label{fig:F06}
\end{figure}

Better prediction does not by itself show that a model uses its interaction input. We therefore compare factual, zero, and shuffled point motion $P$, holding the initial observation $I_0$ and camera geometry $\Pi$ fixed. The factual condition uses the recorded mover motion. Zero motion holds the selected points fixed in the reference frame, while shuffled motion replaces their interval velocities with those of a compatible donor. Both retain the recipient's initial observation and camera. With a moving camera, a physically stationary point may still move in the image. For reference LPIPS $E_j$ on window $j$ among $N_{\mathrm{eval}}$ windows, the paired gaps are
\begin{equation}
 \sensgap=\frac{1}{N_{\mathrm{eval}}}\sum_{j=1}^{N_{\mathrm{eval}}}(E_j^{\mathrm{shuffled}}-E_j^{\mathrm{factual}}),
 \qquad
 \zerogap=\frac{1}{N_{\mathrm{eval}}}\sum_{j=1}^{N_{\mathrm{eval}}}(E_j^{\mathrm{zero}}-E_j^{\mathrm{factual}}).
 \label{eq:utility}
\end{equation}
Positive gaps indicate that factual motion helps predict its matching future. They are reported alongside factual prediction error. Figure~\ref{fig:F06} reports absolute LPIPS, so prediction error and sensitivity to the motion can be read together. This diagnostic uses the same fixed-budget checkpoints as the source-composition study, so its factual errors match the Full column of Table~\ref{tab:TR} rather than the fully trained benchmark of Table~\ref{tab:T01}.

The effect is largest on \geniesim{} and Deform360. On \geniesim{}, \method{} has factual LPIPS of 0.2217, rising to 0.2621 with zero motion and 0.3194 with shuffled motion; the shuffled-motion gap is about 0.098, against a near-zero gap for \basemodel{}. On \yamxdof{}, the corresponding values are 0.2293, 0.2388, and 0.2430, a smaller but still positive gap, whereas \basemodel{} changes little across the three conditions.

Deform360 likewise combines lower factual error (0.2774 to 0.2204) with a larger shuffled-motion gap (0.0536 to 0.0860). On DROID 100\%, the shuffled gap grows from 0.0693 to 0.0774 and the zero-motion gap from 0.0265 to 0.0441. \behavior{} is a useful contrast: factual prediction improves, but full-frame LPIPS barely responds to the motion controls. Among the evaluated domains, only \behavior{} has a mobile base. Base motion displaces most of the frame and reaches the model through the camera input, which these controls hold fixed, so perturbing the mover's point motion leaves most of the full-frame error unchanged. Its wrist and external views also carry base and gripper motion together, which further weakens the link between the mover condition and a full-frame metric. Interaction pretraining thus improves both prediction and reliance on the supplied motion, most clearly on \geniesim{}, Deform360, and DROID.

Section~\ref{sec:ood} complements this diagnostic by scoring specified interactions on the task they accomplish.
\FloatBarrier

\subsection{Complete conditioning gaps}\label{app:conditioning-results}
Table~\ref{tab:TC} reports the paired motion-conditioning gaps. Negative values that round to zero retain the sign of the underlying estimate.
\begin{table}[htbp]
\centering
\caption{Motion-conditioning utility (means and available SEM; $N$ windows). Positive paired LPIPS gaps indicate that factual motion improves prediction. Bold marks larger gaps within each pair, including ties at displayed precision, not physical-response accuracy. Gaps are computed before rounding.}
\label{tab:TC}
\footnotesize
\setlength{\tabcolsep}{3pt}
\renewcommand{\arraystretch}{1.15}
\begin{tabularx}{\linewidth}{@{}lY{1}Y{1}Y{1}Y{1}Y{1}}
\toprule
Setting & \multicolumn{2}{c}{$\Delta_{\mathrm{sens}}$} & \multicolumn{2}{c}{$\Delta_{\mathrm{zero}}$} & N \\
 & \basemodel{} & \method{} & \basemodel{} & \method{} &  \\
\midrule
Deform360 & \shortstack{0.0536\\{\scriptsize $\pm$ 0.0058}} & \bestcell \shortstack{\textbf{0.0860}\\{\scriptsize $\pm$ 0.0071}} & \shortstack{0.0171\\{\scriptsize $\pm$ 0.0035}} & \bestcell \shortstack{\textbf{0.0478}\\{\scriptsize $\pm$ 0.0050}} & 91 \\
MECKA & \shortstack{0.0384\\{\scriptsize $\pm$ 0.0026}} & \bestcell \shortstack{\textbf{0.0416}\\{\scriptsize $\pm$ 0.0027}} & \shortstack{0.0072\\{\scriptsize $\pm$ 0.0016}} & \bestcell \shortstack{\textbf{0.0094}\\{\scriptsize $\pm$ 0.0016}} & 200 \\
\behavior{} & \bestcell \shortstack{\textbf{0.0000}\\{\scriptsize $\pm$ 0.0001}} & \bestcell \shortstack{\textbf{-0.0000}\\{\scriptsize $\pm$ 0.0001}} & \bestcell \shortstack{\textbf{0.0001}\\{\scriptsize $\pm$ 0.0001}} & \softcell \shortstack{0.0000\\{\scriptsize $\pm$ 0.0001}} & 200 \\
\yamxdof{} & 0.0000 & \bestcell \textbf{0.0137} & 0.0000 & \bestcell \textbf{0.0095} & 200 \\
\geniesim{} & -0.0001 & \bestcell \textbf{0.0977} & -0.0001 & \bestcell \textbf{0.0404} & 53 \\
\sgdphysx{} & \bestcell \shortstack{\textbf{0.0032}\\{\scriptsize $\pm$ 0.0012}} & \softcell \shortstack{0.0031\\{\scriptsize $\pm$ 0.0015}} & \shortstack{-0.0001\\{\scriptsize $\pm$ 0.0013}} & \bestcell \shortstack{\textbf{0.0003}\\{\scriptsize $\pm$ 0.0021}} & 200 \\
DROID (100\%) & \shortstack{0.0693\\{\scriptsize $\pm$ 0.0039}} & \bestcell \shortstack{\textbf{0.0774}\\{\scriptsize $\pm$ 0.0037}} & \shortstack{0.0265\\{\scriptsize $\pm$ 0.0021}} & \bestcell \shortstack{\textbf{0.0441}\\{\scriptsize $\pm$ 0.0023}} & 200 \\
DROID (10\%) & \shortstack{0.0383\\{\scriptsize $\pm$ 0.0034}} & \bestcell \shortstack{\textbf{0.0527}\\{\scriptsize $\pm$ 0.0041}} & \shortstack{0.0036\\{\scriptsize $\pm$ 0.0018}} & \bestcell \shortstack{\textbf{0.0118}\\{\scriptsize $\pm$ 0.0017}} & 200 \\
\bottomrule
\end{tabularx}
\par\medskip
\end{table}

\FloatBarrier

\subsection{Source composition}\label{app:source-results}
The source-composition study asks which experience the predictor learns from. We compare \robotonly{}, \robothuman{}, \robotscene{}, and \method{}, which uses the Full mixture of Appendix~\ref{app:data}. Figure~\ref{fig:F04} evaluates these programs directly on the six source domains, before adaptation.

\begin{figure}[htbp]
\centering
\includegraphics[width=\linewidth]{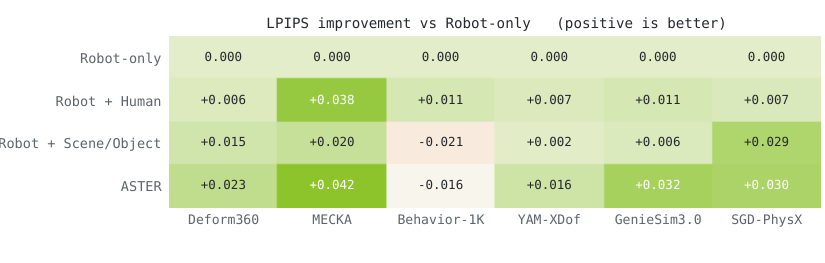}
\caption{Effect of pretraining source composition. Cells show \robotonly{} LPIPS minus the corresponding program's LPIPS; positive values indicate improvement. Columns evaluate direct prediction on the six source domains. Full denotes the \method{} mixture. These programs share a fixed, shorter training budget than the fully trained model in Table~\ref{tab:T01}, so their absolute errors are at or above the benchmark and are compared only to one another. The full mixture improves over \robotonly{} in every domain except \behavior{}.}
\label{fig:F04}
\end{figure}

These programs use a fixed, shorter training budget than the fully trained model in Table~\ref{tab:T01}, so we compare them with one another.

\paragraph{Broader experience improves direct prediction.}
The Full mixture improves LPIPS over \robotonly{} in five of the six source domains and gives the lowest LPIPS of the four programs in five. The largest reduction is on \geniesim{} (12.8\%), followed by \sgdphysx{} (9.9\%), MECKA (9.8\%), Deform360 (9.3\%), and \yamxdof{} (6.6\%); \behavior{} is the exception, where the Full mixture does not improve over \robotonly{}. The benefit of non-robot experience thus reaches robot and object domains, not only the human-data domain.

\paragraph{Source contributions are domain dependent.}
Adding human data gives its largest absolute LPIPS improvement on MECKA, from 0.4333 to 0.3949, and adding scene and object data helps most on \sgdphysx{}. The programs are not uniformly ordered: \robothuman{} is strongest on \behavior{}, where \robotscene{} even trails \robotonly{}. The sources therefore provide complementary coverage rather than an additive gain in every domain.

\paragraph{Complete results.}
Table~\ref{tab:TR} reports three video metrics for the four source programs. Bold marks the best mean in each column.
\begin{table}[tbp]
\centering
\caption{Source-composition results. The three panels evaluate source programs before adaptation. Entries show means and SEM. \method{} uses the full mixture. Bold marks the best mean within each column.}
\label{tab:TR}
\footnotesize
\setlength{\tabcolsep}{3pt}
\renewcommand{\arraystretch}{1.15}
\par\smallskip\textbf{LPIPS $\downarrow$: direct source-domain prediction}\par\smallskip
\begin{tabularx}{\linewidth}{@{}lY{0.99}Y{0.97}Y{1.04}Y{0.98}Y{1.04}Y{0.98}}
\toprule
Pretraining sources & Deform360 & MECKA & \behavior{} & \yamxdof{} & \geniesim{} & \sgdphysx{} \\
\midrule
\robotonly{} & \shortstack{0.2430\\{\scriptsize $\pm$ 0.0079}} & \shortstack{0.4333\\{\scriptsize $\pm$ 0.0078}} & \shortstack{0.3671\\{\scriptsize $\pm$ 0.0046}} & \shortstack{0.2456\\{\scriptsize $\pm$ 0.0032}} & \shortstack{0.2542\\{\scriptsize $\pm$ 0.0036}} & \shortstack{0.3075\\{\scriptsize $\pm$ 0.0090}} \\
\robothuman{} & \shortstack{0.2372\\{\scriptsize $\pm$ 0.0080}} & \shortstack{0.3949\\{\scriptsize $\pm$ 0.0078}} & \bestcell \shortstack{\textbf{0.3565}\\{\scriptsize $\pm$ 0.0044}} & \shortstack{0.2388\\{\scriptsize $\pm$ 0.0033}} & \shortstack{0.2436\\{\scriptsize $\pm$ 0.0037}} & \shortstack{0.3002\\{\scriptsize $\pm$ 0.0094}} \\
\robotscene{} & \shortstack{0.2281\\{\scriptsize $\pm$ 0.0076}} & \shortstack{0.4135\\{\scriptsize $\pm$ 0.0083}} & \shortstack{0.3882\\{\scriptsize $\pm$ 0.0045}} & \shortstack{0.2440\\{\scriptsize $\pm$ 0.0032}} & \shortstack{0.2481\\{\scriptsize $\pm$ 0.0036}} & \shortstack{0.2786\\{\scriptsize $\pm$ 0.0090}} \\
\method{} & \bestcell \shortstack{\textbf{0.2204}\\{\scriptsize $\pm$ 0.0073}} & \bestcell \shortstack{\textbf{0.3910}\\{\scriptsize $\pm$ 0.0081}} & \softcell \shortstack{0.3828\\{\scriptsize $\pm$ 0.0043}} & \bestcell \shortstack{\textbf{0.2293}\\{\scriptsize $\pm$ 0.0033}} & \bestcell \shortstack{\textbf{0.2217}\\{\scriptsize $\pm$ 0.0038}} & \bestcell \shortstack{\textbf{0.2772}\\{\scriptsize $\pm$ 0.0091}} \\
\bottomrule
\end{tabularx}
\par\medskip
\par\smallskip\textbf{PSNR (dB) $\uparrow$: direct source-domain prediction}\par\smallskip
\begin{tabularx}{\linewidth}{@{}lY{0.99}Y{0.97}Y{1.04}Y{0.98}Y{1.04}Y{0.98}}
\toprule
Pretraining sources & Deform360 & MECKA & \behavior{} & \yamxdof{} & \geniesim{} & \sgdphysx{} \\
\midrule
\robotonly{} & \shortstack{15.249\\{\scriptsize $\pm$ 0.242}} & \shortstack{15.325\\{\scriptsize $\pm$ 0.200}} & \bestcell \shortstack{\textbf{16.597}\\{\scriptsize $\pm$ 0.202}} & \shortstack{19.452\\{\scriptsize $\pm$ 0.179}} & \shortstack{17.055\\{\scriptsize $\pm$ 0.238}} & \shortstack{17.093\\{\scriptsize $\pm$ 0.337}} \\
\robothuman{} & \shortstack{15.785\\{\scriptsize $\pm$ 0.226}} & \shortstack{16.085\\{\scriptsize $\pm$ 0.210}} & \shortstack{16.422\\{\scriptsize $\pm$ 0.224}} & \shortstack{19.753\\{\scriptsize $\pm$ 0.191}} & \shortstack{17.287\\{\scriptsize $\pm$ 0.265}} & \shortstack{17.829\\{\scriptsize $\pm$ 0.353}} \\
\robotscene{} & \shortstack{15.666\\{\scriptsize $\pm$ 0.237}} & \shortstack{15.631\\{\scriptsize $\pm$ 0.204}} & \shortstack{15.992\\{\scriptsize $\pm$ 0.205}} & \shortstack{19.453\\{\scriptsize $\pm$ 0.181}} & \shortstack{17.003\\{\scriptsize $\pm$ 0.233}} & \shortstack{18.440\\{\scriptsize $\pm$ 0.383}} \\
\method{} & \bestcell \shortstack{\textbf{15.996}\\{\scriptsize $\pm$ 0.216}} & \bestcell \shortstack{\textbf{16.131}\\{\scriptsize $\pm$ 0.216}} & \softcell \shortstack{16.079\\{\scriptsize $\pm$ 0.219}} & \bestcell \shortstack{\textbf{20.468}\\{\scriptsize $\pm$ 0.213}} & \bestcell \shortstack{\textbf{18.012}\\{\scriptsize $\pm$ 0.265}} & \bestcell \shortstack{\textbf{18.703}\\{\scriptsize $\pm$ 0.412}} \\
\bottomrule
\end{tabularx}
\par\medskip
\par\smallskip\textbf{SSIM $\uparrow$: direct source-domain prediction}\par\smallskip
\begin{tabularx}{\linewidth}{@{}lY{0.99}Y{0.97}Y{1.04}Y{0.98}Y{1.04}Y{0.98}}
\toprule
Pretraining sources & Deform360 & MECKA & \behavior{} & \yamxdof{} & \geniesim{} & \sgdphysx{} \\
\midrule
\robotonly{} & \shortstack{0.7587\\{\scriptsize $\pm$ 0.0080}} & \shortstack{0.4952\\{\scriptsize $\pm$ 0.0095}} & \shortstack{0.6836\\{\scriptsize $\pm$ 0.0066}} & \shortstack{0.7788\\{\scriptsize $\pm$ 0.0050}} & \shortstack{0.7396\\{\scriptsize $\pm$ 0.0065}} & \shortstack{0.6807\\{\scriptsize $\pm$ 0.0120}} \\
\robothuman{} & \shortstack{0.7639\\{\scriptsize $\pm$ 0.0075}} & \shortstack{0.5200\\{\scriptsize $\pm$ 0.0097}} & \bestcell \shortstack{\textbf{0.6901}\\{\scriptsize $\pm$ 0.0066}} & \shortstack{0.7879\\{\scriptsize $\pm$ 0.0050}} & \shortstack{0.7536\\{\scriptsize $\pm$ 0.0063}} & \shortstack{0.6850\\{\scriptsize $\pm$ 0.0122}} \\
\robotscene{} & \shortstack{0.7723\\{\scriptsize $\pm$ 0.0075}} & \shortstack{0.5129\\{\scriptsize $\pm$ 0.0097}} & \shortstack{0.6706\\{\scriptsize $\pm$ 0.0070}} & \shortstack{0.7782\\{\scriptsize $\pm$ 0.0049}} & \shortstack{0.7452\\{\scriptsize $\pm$ 0.0065}} & \shortstack{0.7160\\{\scriptsize $\pm$ 0.0114}} \\
\method{} & \bestcell \shortstack{\textbf{0.7754}\\{\scriptsize $\pm$ 0.0072}} & \bestcell \shortstack{\textbf{0.5229}\\{\scriptsize $\pm$ 0.0099}} & \softcell \shortstack{0.6809\\{\scriptsize $\pm$ 0.0069}} & \bestcell \shortstack{\textbf{0.8163}\\{\scriptsize $\pm$ 0.0049}} & \bestcell \shortstack{\textbf{0.7647}\\{\scriptsize $\pm$ 0.0062}} & \bestcell \shortstack{\textbf{0.7191}\\{\scriptsize $\pm$ 0.0113}} \\
\bottomrule
\end{tabularx}
\par\medskip
\end{table}

\FloatBarrier

\subsection{Pretraining scaling}\label{app:scaling}
\begin{figure}[htbp]
\centering
\includegraphics[width=\linewidth]{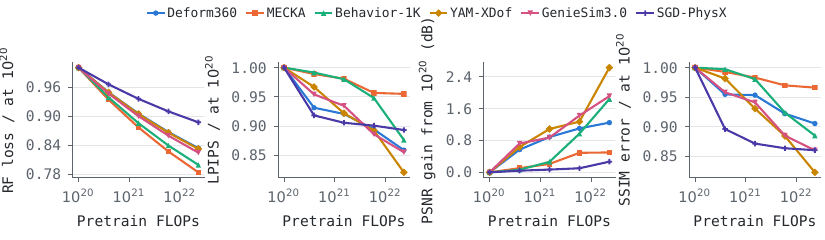}
\caption{Scaling interaction pretraining at fixed model capacity. RF loss, LPIPS, and SSIM error ($1-\mathrm{SSIM}$) are shown relative to the first evaluated checkpoint; PSNR is shown as a gain in dB. All six domains improve on every metric at each step, from $1\times10^{20}$ to $2.3\times10^{22}$ pretraining FLOPs, a 230-fold range.}
\label{fig:F03}
\end{figure}

Figure~\ref{fig:F03} expands the summary in Section~\ref{sec:pretraining} and evaluates five checkpoints of the main pretraining run on the six held-out domains without adaptation. RF loss, LPIPS, and SSIM error ($1-\mathrm{SSIM}$) are normalized to the first evaluated checkpoint, and PSNR is shown as a gain in dB. All six domains improve on all four metrics at every step, from $1\times10^{20}$ to $2.3\times10^{22}$ pretraining FLOPs, a 230-fold range. At the largest budget, RF loss falls to 0.78--0.89 of its initial value and LPIPS to 0.82--0.96; PSNR gains range from 0.27\,dB on \sgdphysx{} to 2.63\,dB on \yamxdof{}, and SSIM error falls to 0.82--0.97 of its initial value. \yamxdof{} and \geniesim{} improve most in sampled-video quality, while MECKA improves more gradually.

\FloatBarrier

\subsection{DROID adaptation}\label{app:droid}
\begin{figure}[!t]
\centering
\includegraphics[width=\linewidth]{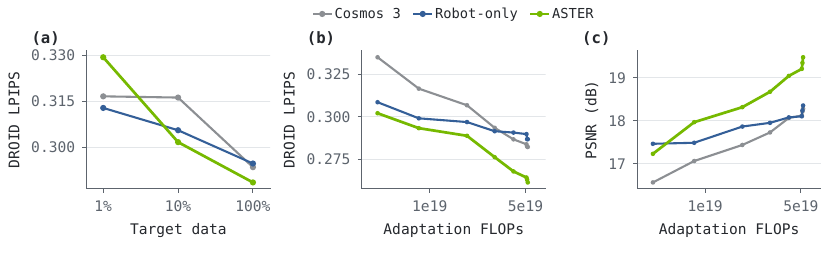}
\caption{DROID adaptation. (a) Target-data availability under a fixed adaptation budget. (b,c) LPIPS and PSNR as additional full-data adaptation compute increases. \method{} has lower LPIPS at every evaluated compute budget and the highest final PSNR. The compute axis excludes pretraining.}
\label{fig:F05}
\end{figure}

DROID, which is excluded from pretraining, tests whether heterogeneous interaction pretraining gives a better starting point for a new robot data source. Figure~\ref{fig:F05} separates two questions: how much target data is needed under a fixed adaptation budget, and how prediction evolves with additional optimization on the full target dataset.

\paragraph{Target-data availability.}
At 1\% target data, \robotonly{} gives the lowest LPIPS (0.3128), and \method{} reaches 0.3294. The ordering reverses at 10\%, where \method{} reaches 0.3016, compared with 0.3162 for \basemodel{} and 0.3055 for \robotonly{}, and \method{} remains best at 100\% under the same fixed budget (0.2884, compared with 0.2934 and 0.2946). Robot-only pretraining is thus the stronger initialization when target data is very scarce, and the broader initialization becomes stronger once adaptation has moderate target coverage.

\paragraph{Adaptation compute.}
With full target data, \method{} has lower LPIPS than both references at every evaluated adaptation budget. At the largest budget, it reaches 0.2613 LPIPS, compared with 0.2822 for \basemodel{} and 0.2868 for \robotonly{}, and 19.48\,dB PSNR, compared with 18.28\,dB and 18.35\,dB.

\begin{table}[tbp]
\centering
\caption{DROID adaptation. LPIPS is compared at matched budgets within each row. The 1\% and 10\% rows use fixed-budget adaptation; the 100\% row uses the final point of the extended full-data trajectory in Figure~\ref{fig:F05}. Bold marks the lowest LPIPS, underline the second lowest.}
\label{tab:TD}
\small
\setlength{\tabcolsep}{4pt}
\renewcommand{\arraystretch}{1.15}
\begin{tabularx}{\linewidth}{@{}lY{1}Y{1}Y{1}}
\toprule
Target data & \basemodel{} LPIPS $\downarrow$ & \robotonly{} LPIPS $\downarrow$ & \method{} LPIPS $\downarrow$ \\
\midrule
1\% target data & \underline{0.3166} & \bestcell \textbf{0.3128} & \softcell 0.3294 \\
10\% target data & 0.3162 & \underline{0.3055} & \bestcell \textbf{0.3016} \\
100\% target data & \underline{0.2822} & 0.2868 & \bestcell \textbf{0.2613} \\
\bottomrule
\end{tabularx}
\par\medskip
\end{table}

Table~\ref{tab:TD} summarizes the fixed-budget 1\% and 10\% results and the endpoint of the full-data trajectory; Table~\ref{tab:T01} reports a separate full-data benchmark run. With Appendix~\ref{app:benchmark}, these results show that interaction-pretrained initialization improves prediction within the pretraining domains and on a new robot dataset.
\FloatBarrier

\subsection{Interface and optimization ablations}\label{app:ablations}
Three ablations in Table~\ref{tab:T02} test downstream reuse and the design of the conditioning pathway. They vary the action interface, the conditioning signals, and the trainable parameter scope.

\paragraph{Native-action transfer.}
Table~\ref{tab:T02}(a) asks whether the benefit of \method{} initialization survives a change of control interface, replacing visual conditioning with native robot actions on DROID 10\%. Under native actions, \method{} lowers LPIPS from 0.3191 to 0.3114 (2.4\%) and raises PSNR from 16.908 to 17.300\,dB, with SSIM essentially unchanged (0.7136 and 0.7130), and native $\sensgap$ increases from 0.0319 to 0.0395. The gain is smaller than under visual conditioning, where LPIPS falls from 0.3162 to 0.3016 (4.6\%), and of the same order as the marginal SEM.

\paragraph{Motion and camera conditioning.}
Starting from \basemodel{}, we train with motion only, camera only, or both under the same target recipe. Combining the two gives the lowest LPIPS on both DROID (1\%) and MECKA (0.3166 versus 0.3313 and 0.3660 on DROID; 0.4026 versus 0.4231 and 0.4406 on MECKA) and the highest PSNR and SSIM in both settings. Mover motion and camera geometry thus carry complementary information.

\paragraph{Optimization scope.}
Restricted optimization updates the conditioning modules and selected generation-side key/value projections; staged joint optimization starts from this scope and then expands to the generation branch (Appendix~\ref{app:scope}). Staged joint optimization lowers LPIPS in 9 of the 10 paired settings, including MECKA (0.4408 to 0.4026) and \sgdphysx{} (0.3327 to 0.2948). \behavior{} is the exception, with a small advantage for restricted optimization (0.3981 versus 0.3996). Adapting the predictor itself, rather than only the conditioning pathway, is therefore the better default.

\begin{table}[t]
\centering
\caption{\textbf{Design choices.} LPIPS ($\downarrow$) from \basemodel{} initialization under a matched adaptation recipe. Left: conditioning signals, with staged joint optimization (DROID with 1\% target data). Right: optimization scope, restricted (conditioning modules and generation-side key/value projections) versus staged joint (then the broader generation branch). Full metrics and SEM are in Appendix Table~\ref{tab:T02}.}
\label{tab:design}
\small
\setlength{\tabcolsep}{4pt}
\renewcommand{\arraystretch}{1.08}
\begin{minipage}[t]{0.43\linewidth}
\vspace{0pt}\centering
\begin{tabularx}{\linewidth}{@{}lY{1}Y{1}@{}}
\toprule
Input & DROID & MECKA \\
\midrule
Motion only & 0.3313 & 0.4231 \\
Camera only & 0.3660 & 0.4406 \\
Motion + camera & \bestcell \textbf{0.3166} & \bestcell \textbf{0.4026} \\
\bottomrule
\end{tabularx}
\end{minipage}\hfill
\begin{minipage}[t]{0.54\linewidth}
\vspace{0pt}\centering
\begin{tabularx}{\linewidth}{@{}lY{1}Y{1}@{}}
\toprule
Setting & Restricted & Staged joint \\
\midrule
MECKA & 0.4408 & \bestcell \textbf{0.4026} \\
\sgdphysx{} & 0.3327 & \bestcell \textbf{0.2948} \\
\behavior{} & \bestcell \textbf{0.3981} & 0.3996 \\
\midrule
\multicolumn{3}{@{}l@{}}{Staged joint is better in 9 of 10 paired settings.} \\
\bottomrule
\end{tabularx}
\end{minipage}
\end{table}

\begin{table}[tbp]
\centering
\caption{Interface and optimization ablations. Panels compare (a) initialization within each action interface, (b) motion and camera inputs, and (c) optimization scope. Entries show means and available SEM, including both Visual and Native results in (a). Dashes denote unavailable values. Bold marks the best mean within each comparison.}
\label{tab:T02}
\footnotesize
\setlength{\tabcolsep}{3pt}
\renewcommand{\arraystretch}{1.15}
\par\smallskip\textbf{(a) Initialization $\times$ action interface}\par\smallskip
\begin{tabularx}{\linewidth}{@{}lY{1}Y{1}Y{1}Y{1}Y{1}Y{1}}
\toprule
Target & Initialization & Interface & LPIPS $\downarrow$ & PSNR (dB) $\uparrow$ & SSIM $\uparrow$ & $\Delta_{\mathrm{sens}}$ \\
\midrule
DROID (10\%) & \basemodel{} & Visual & \shortstack{0.3162\\{\scriptsize $\pm$ 0.0053}} & \shortstack{16.917\\{\scriptsize $\pm$ 0.262}} & \shortstack{0.7134\\{\scriptsize $\pm$ 0.0074}} & \shortstack{0.0383\\{\scriptsize $\pm$ 0.0034}} \\
DROID (10\%) & \method{} & Visual & \bestcell \shortstack{\textbf{0.3016}\\{\scriptsize $\pm$ 0.0056}} & \bestcell \shortstack{\textbf{17.337}\\{\scriptsize $\pm$ 0.280}} & \bestcell \shortstack{\textbf{0.7204}\\{\scriptsize $\pm$ 0.0077}} & \bestcell \shortstack{\textbf{0.0527}\\{\scriptsize $\pm$ 0.0041}} \\
DROID (10\%) & \basemodel{} & Native & \shortstack{0.3191\\{\scriptsize $\pm$ 0.0052}} & \shortstack{16.908\\{\scriptsize $\pm$ 0.260}} & \bestcell \shortstack{\textbf{0.7136}\\{\scriptsize $\pm$ 0.0075}} & \shortstack{0.0319\\{\scriptsize $\pm$ 0.0037}} \\
DROID (10\%) & \method{} & Native & \bestcell \shortstack{\textbf{0.3114}\\{\scriptsize $\pm$ 0.0057}} & \bestcell \shortstack{\textbf{17.300}\\{\scriptsize $\pm$ 0.282}} & \softcell \shortstack{0.7130\\{\scriptsize $\pm$ 0.0075}} & \bestcell \shortstack{\textbf{0.0395}\\{\scriptsize $\pm$ 0.0043}} \\
\bottomrule
\end{tabularx}
\par\medskip
\par\smallskip\textbf{(b) Conditioning inputs; \basemodel{} initialization}\par\smallskip
\begin{tabularx}{\linewidth}{@{}lY{1.25}Y{1.1}Y{0.9}Y{1}Y{0.75}}
\toprule
Target & Input & Optimization & LPIPS $\downarrow$ & PSNR (dB) $\uparrow$ & SSIM $\uparrow$ \\
\midrule
DROID (1\%) & Motion only & Staged joint & \shortstack{0.3313\\{\scriptsize $\pm$ 0.0047}} & \shortstack{16.491\\{\scriptsize $\pm$ 0.208}} & \shortstack{0.6971\\{\scriptsize $\pm$ 0.0069}} \\
DROID (1\%) & Camera only & Staged joint & \shortstack{0.3660\\{\scriptsize $\pm$ 0.0039}} & \shortstack{15.411\\{\scriptsize $\pm$ 0.170}} & \shortstack{0.6670\\{\scriptsize $\pm$ 0.0066}} \\
DROID (1\%) & Motion + camera & Staged joint & \bestcell \shortstack{\textbf{0.3166}\\{\scriptsize $\pm$ 0.0058}} & \bestcell \shortstack{\textbf{16.941}\\{\scriptsize $\pm$ 0.275}} & \bestcell \shortstack{\textbf{0.7084}\\{\scriptsize $\pm$ 0.0078}} \\
MECKA & Motion only & Staged joint & \shortstack{0.4231\\{\scriptsize $\pm$ 0.0080}} & \shortstack{15.469\\{\scriptsize $\pm$ 0.204}} & \shortstack{0.5019\\{\scriptsize $\pm$ 0.0095}} \\
MECKA & Camera only & Staged joint & \shortstack{0.4406\\{\scriptsize $\pm$ 0.0076}} & \shortstack{14.945\\{\scriptsize $\pm$ 0.186}} & \shortstack{0.4872\\{\scriptsize $\pm$ 0.0093}} \\
MECKA & Motion + camera & Staged joint & \bestcell \shortstack{\textbf{0.4026}\\{\scriptsize $\pm$ 0.0079}} & \bestcell \shortstack{\textbf{15.828}\\{\scriptsize $\pm$ 0.206}} & \bestcell \shortstack{\textbf{0.5123}\\{\scriptsize $\pm$ 0.0097}} \\
\bottomrule
\end{tabularx}
\par\medskip
\par\smallskip\textbf{(c) Optimization scope; \basemodel{} initialization}\par\smallskip
\begin{tabularx}{\linewidth}{@{}lY{1}Y{1}Y{1}Y{1}Y{1}Y{1}}
\toprule
Target / input & \multicolumn{2}{c}{LPIPS $\downarrow$} & \multicolumn{2}{c}{PSNR (dB) $\uparrow$} & \multicolumn{2}{c}{SSIM $\uparrow$} \\
 & Restricted & Staged joint & Restricted & Staged joint & Restricted & Staged joint \\
\midrule
DROID (1\%) & --- & \shortstack{0.3166\\{\scriptsize $\pm$ 0.0058}} & --- & \shortstack{16.941\\{\scriptsize $\pm$ 0.275}} & --- & \shortstack{0.7084\\{\scriptsize $\pm$ 0.0078}} \\
DROID (10\%) & \shortstack{0.3307\\{\scriptsize $\pm$ 0.0049}} & \bestcell \shortstack{\textbf{0.3162}\\{\scriptsize $\pm$ 0.0055}} & \shortstack{16.702\\{\scriptsize $\pm$ 0.234}} & \bestcell \shortstack{\textbf{16.917}\\{\scriptsize $\pm$ 0.262}} & \shortstack{0.6962\\{\scriptsize $\pm$ 0.0074}} & \bestcell \shortstack{\textbf{0.7134}\\{\scriptsize $\pm$ 0.0074}} \\
DROID (100\%) & \shortstack{0.3166\\{\scriptsize $\pm$ 0.0052}} & \bestcell \shortstack{\textbf{0.2934}\\{\scriptsize $\pm$ 0.0052}} & \shortstack{17.118\\{\scriptsize $\pm$ 0.259}} & \bestcell \shortstack{\textbf{17.530}\\{\scriptsize $\pm$ 0.276}} & \shortstack{0.7092\\{\scriptsize $\pm$ 0.0075}} & \bestcell \shortstack{\textbf{0.7285}\\{\scriptsize $\pm$ 0.0074}} \\
\shortstack[l]{DROID (1\%) /\\Motion only} & \shortstack{0.3503\\{\scriptsize $\pm$ 0.0041}} & \bestcell \shortstack{\textbf{0.3313}\\{\scriptsize $\pm$ 0.0047}} & \shortstack{15.822\\{\scriptsize $\pm$ 0.175}} & \bestcell \shortstack{\textbf{16.491}\\{\scriptsize $\pm$ 0.208}} & \shortstack{0.6821\\{\scriptsize $\pm$ 0.0069}} & \bestcell \shortstack{\textbf{0.6971}\\{\scriptsize $\pm$ 0.0069}} \\
\shortstack[l]{DROID (1\%) /\\Camera only} & \shortstack{0.4030\\{\scriptsize $\pm$ 0.0038}} & \bestcell \shortstack{\textbf{0.3660}\\{\scriptsize $\pm$ 0.0039}} & \shortstack{14.489\\{\scriptsize $\pm$ 0.161}} & \bestcell \shortstack{\textbf{15.411}\\{\scriptsize $\pm$ 0.170}} & \shortstack{0.6280\\{\scriptsize $\pm$ 0.0069}} & \bestcell \shortstack{\textbf{0.6670}\\{\scriptsize $\pm$ 0.0066}} \\
MECKA & \shortstack{0.4408\\{\scriptsize $\pm$ 0.0073}} & \bestcell \shortstack{\textbf{0.4026}\\{\scriptsize $\pm$ 0.0079}} & \shortstack{15.114\\{\scriptsize $\pm$ 0.184}} & \bestcell \shortstack{\textbf{15.828}\\{\scriptsize $\pm$ 0.206}} & \shortstack{0.4866\\{\scriptsize $\pm$ 0.0091}} & \bestcell \shortstack{\textbf{0.5123}\\{\scriptsize $\pm$ 0.0097}} \\
MECKA / Motion only & \shortstack{0.4327\\{\scriptsize $\pm$ 0.0076}} & \bestcell \shortstack{\textbf{0.4231}\\{\scriptsize $\pm$ 0.0080}} & \shortstack{15.301\\{\scriptsize $\pm$ 0.185}} & \bestcell \shortstack{\textbf{15.469}\\{\scriptsize $\pm$ 0.204}} & \shortstack{0.4973\\{\scriptsize $\pm$ 0.0091}} & \bestcell \shortstack{\textbf{0.5019}\\{\scriptsize $\pm$ 0.0095}} \\
MECKA / Camera only & \shortstack{0.4655\\{\scriptsize $\pm$ 0.0075}} & \bestcell \shortstack{\textbf{0.4406}\\{\scriptsize $\pm$ 0.0076}} & \shortstack{14.463\\{\scriptsize $\pm$ 0.183}} & \bestcell \shortstack{\textbf{14.945}\\{\scriptsize $\pm$ 0.186}} & \shortstack{0.4701\\{\scriptsize $\pm$ 0.0092}} & \bestcell \shortstack{\textbf{0.4872}\\{\scriptsize $\pm$ 0.0093}} \\
Deform360 & \shortstack{0.2843\\{\scriptsize $\pm$ 0.0087}} & \bestcell \shortstack{\textbf{0.2774}\\{\scriptsize $\pm$ 0.0077}} & \bestcell \shortstack{\textbf{14.233}\\{\scriptsize $\pm$ 0.199}} & \shortstack{14.175\\{\scriptsize $\pm$ 0.187}} & \shortstack{0.7356\\{\scriptsize $\pm$ 0.0085}} & \bestcell \shortstack{\textbf{0.7407}\\{\scriptsize $\pm$ 0.0078}} \\
\sgdphysx{} & \shortstack{0.3327\\{\scriptsize $\pm$ 0.0094}} & \bestcell \shortstack{\textbf{0.2948}\\{\scriptsize $\pm$ 0.0096}} & \shortstack{18.508\\{\scriptsize $\pm$ 0.329}} & \bestcell \shortstack{\textbf{18.531}\\{\scriptsize $\pm$ 0.400}} & \shortstack{0.6873\\{\scriptsize $\pm$ 0.0119}} & \bestcell \shortstack{\textbf{0.7065}\\{\scriptsize $\pm$ 0.0118}} \\
\behavior{} & \bestcell \shortstack{\textbf{0.3981}\\{\scriptsize $\pm$ 0.0033}} & \shortstack{0.3996\\{\scriptsize $\pm$ 0.0041}} & \bestcell \shortstack{\textbf{15.934}\\{\scriptsize $\pm$ 0.222}} & \shortstack{15.377\\{\scriptsize $\pm$ 0.195}} & \bestcell \shortstack{\textbf{0.6735}\\{\scriptsize $\pm$ 0.0066}} & \shortstack{0.6608\\{\scriptsize $\pm$ 0.0066}} \\
\bottomrule
\end{tabularx}
\par\medskip
\end{table}

\FloatBarrier

\FloatBarrier

\section{Out-of-distribution execution protocol}\label{app:interactive}
This appendix details the out-of-distribution execution study in Section~\ref{sec:ood}. Perceptual similarity to a recorded video does not by itself establish physical consistency \citep{motamed2025physicsiq}, so this study scores visible execution instead.

\subsection{Tasks and targets}
Two procedural tasks are studied: painting a character on a wall and laser-cutting a contour from a sheet. Adaptation covers uppercase \texttt{I}, \texttt{C}, \texttt{L}, \texttt{R} and circle, square, and triangle contours. The three evaluation conditions are: seen targets; unseen targets, formed by a letter-case change or by a new contour or size (circle to a closed semicircle, square to a rectangle, triangle to a trapezoid, and a circle whose radius lies outside the adapted range); and appearance shifts of lighting, texture, color, or background applied to seen targets. Each condition uses four targets in two scene layouts, for $N_{\mathrm{eval}}=8$ videos per task, condition, and model. Out-of-distribution is defined relative to the adaptation data. Each case is prepared in three stages, described next: authoring the interaction, constructing the initial frame, and running the two systems. Every scored video is generated from the frozen inputs of these stages.

\subsection{Authoring the interaction}
The interaction for each case is authored offline rather than drawn by hand. From the task specification (the target identity, its position and size, and the supported tool speed), an offline code-generation agent writes a trajectory program that moves the mover (the paint roller or the laser head) along the intended path. Each program is executed in a geometry renderer and verified against the specification for contour shape, position, size, and speed; where a program fails a check it is corrected and re-verified. The verified programs and the interaction inputs derived from them are frozen before any video is generated. The study therefore measures task execution given a valid interaction. The interaction input passed to \method{} is read directly off the frozen program: mover point motion $P$ over the ten-second horizon and camera geometry $\Pi$. No target mask, final-state image, or reference video is ever included in the interaction input.

\subsection{Constructing the initial frame}
Initial frames are constructed rather than photographed, so that geometry and appearance can be controlled separately. A rendered scene fixes the geometry and the tool's starting pose on a blank, mark-free work surface; image editing then gives the scene the realistic appearance used for the seen targets, and each appearance shift applies one further edit that changes a single attribute: color, lighting, texture, or background. These edits preserve the layout and tool pose approximately rather than pixel-exactly. One frame is prepared per task, layout, and appearance and is shared by the targets that use it: a seen target and its unseen counterpart share a frame and differ only in the interaction input and text, while an appearance shift reuses the seen target's interaction input and text and differs only in the frame. Each frame is checked before use to confirm that the workspace is visible, the tool is at its start position, and no target mark is already present.

\subsection{Running the two systems}
Both systems cover the same ten-second task horizon from the same initial frame, with sampling settings matched where possible. \method{} receives $(I_0,c,P,\Pi)$. \wanbaseline{} receives $I_0$ and the same task text $c$, which names the target, its position, and its size, but no trajectory. Neither model receives a reference video, a final-state image, or a target mask. One seed is assigned per video before generation, and each scored video is the single generation from its final, frozen inputs; every generated video is scored, and failures remain in the denominator.

The study thus compares two ways to specify a task: text alone, and text with an explicit interaction.

\subsection{Scoring}
Two authors independently score every video with model identity hidden and order randomized, viewing the initial frame, the task text, and eight frames sampled at $t/T = 0, 1/7, \dots, 6/7, 1$. Target accuracy requires the final frame to show the requested character or contour at the intended position and scale, with no extra mark of comparable size; the lowercase \texttt{i} must retain its dot, the semicircle must be closed, the rectangle must be visibly non-square, and the enlarged circle must be visibly larger than the adapted one. Process validity requires that no mark appears before the tool reaches it, that the mark forms where the tool acts, and that completed marks, the tool, and the material persist without duplication or discontinuity. A tool recolored together with the paint is not itself a process failure. Target and process are scored independently, so a correct final result obtained through an implausible process fails only the second. Disagreements are resolved by discussion; raters agreed on 90\% of target and 88\% of process judgments beforehand.

\subsection{Detailed results}\label{app:ood-results}
\begin{table}[tbp]
\centering
\caption{Out-of-distribution interaction execution. Counts are videos passing each judgment out of $N$, scored blind by two authors. Seen and unseen targets are defined relative to the task-adaptation data. \method{} receives the interaction input (point flow and camera); \wanbaseline{} receives the same task text without it. Shading marks the higher count in each pair.}
\label{tab:T03}
\footnotesize
\setlength{\tabcolsep}{4pt}
\renewcommand{\arraystretch}{1.15}
\begin{tabularx}{\linewidth}{@{}llY{1}Y{1}Y{1}Y{1}@{}}
\toprule
 & & \multicolumn{2}{c}{\wanbaseline{}} & \multicolumn{2}{c}{\method{}} \\
\cmidrule(lr){3-4}\cmidrule(lr){5-6}
Task & Condition & Target & Process & Target & Process \\
\midrule
Painting & Seen targets & 4/8 & 2/8 & \bestcell \textbf{7/8} & \bestcell \textbf{6/8} \\
 & Unseen targets & 2/8 & 1/8 & \bestcell \textbf{6/8} & \bestcell \textbf{5/8} \\
 & Appearance shift & 3/8 & 1/8 & \bestcell \textbf{6/8} & \bestcell \textbf{7/8} \\
 & \textit{All} & 9/24 & 4/24 & \bestcell \textbf{19/24} & \bestcell \textbf{18/24} \\ \midrule
Laser cutting & Seen targets & 5/8 & 2/8 & \bestcell \textbf{8/8} & \bestcell \textbf{6/8} \\
 & Unseen targets & 2/8 & 1/8 & \bestcell \textbf{6/8} & \bestcell \textbf{5/8} \\
 & Appearance shift & 4/8 & 1/8 & \bestcell \textbf{7/8} & \bestcell \textbf{6/8} \\
 & \textit{All} & 11/24 & 4/24 & \bestcell \textbf{21/24} & \bestcell \textbf{17/24} \\
\bottomrule
\end{tabularx}
\end{table}

\paragraph{Unseen targets.}
Pooling both tasks, \method{} reaches the target in 15 of 16 seen cases and 12 of 16 unseen cases, whereas \wanbaseline{} falls from 9 of 16 to 4 of 16. The requested changes are easy to state geometrically but hard to state in text: letter case, a closed semicircle, and an explicit radius are all specified exactly by the interaction input, while the text-conditioned model frequently produces the uppercase form or the trained contour. Retaining most of the seen-target accuracy indicates that execution follows the supplied interaction rather than recalling shapes encountered during adaptation.

\paragraph{Appearance shifts.}
Under lighting, texture, color, and background changes with the target held fixed, \method{} reaches 13 of 16 on both judgments, close to its seen-target result, as expected for a condition expressed as geometry rather than appearance.

\paragraph{Valid outcome versus valid process.}
The two judgments separate most clearly for the text-conditioned model. Of the 20 cases in which \wanbaseline{} produces the correct final result, 12 reach it through a process the raters rejected, with marks appearing before the tool arrives or strokes advancing discontinuously; for \method{}, the corresponding figure is 10 of 40. Overall, process validity is 35 of 48 for \method{} and 8 of 48 for \wanbaseline{}. Aggregate video metrics and final-frame inspection would both miss this distinction, which becomes visible only in the intermediate frames.

\subsection{Layout split}
The second scene layout is more difficult for both models. Pooled across the three conditions, target accuracy is 24 of 24 for \method{} and 16 of 24 for \wanbaseline{} in the first layout, and 16 of 24 versus 4 of 24 in the second; process validity is 23 of 24 versus 6 of 24 and 12 of 24 versus 2 of 24. Because \wanbaseline{} never receives a trajectory, this layout gap reflects general scene difficulty rather than conditioning alignment. \method{} leads on both judgments in both layouts.

\subsection{Misregistration diagnostic}\label{app:ood-misregistration}
Because the appearance edits preserve the tool pose only approximately, the visible tool in the initial frame is sometimes offset from the point-flow start. In these cases \method{} continues to follow the supplied flow, at a modest cost in visual quality; observed artifacts include a duplicated hand or tool and, where the roller leaves the wall, an absence of paint consistent with local contact.

\subsection{Qualitative examples}\label{app:ood-qualitative}
\begin{figure}[p]
\centering
\includegraphics[page=2,width=\linewidth,height=0.85\textheight,keepaspectratio]{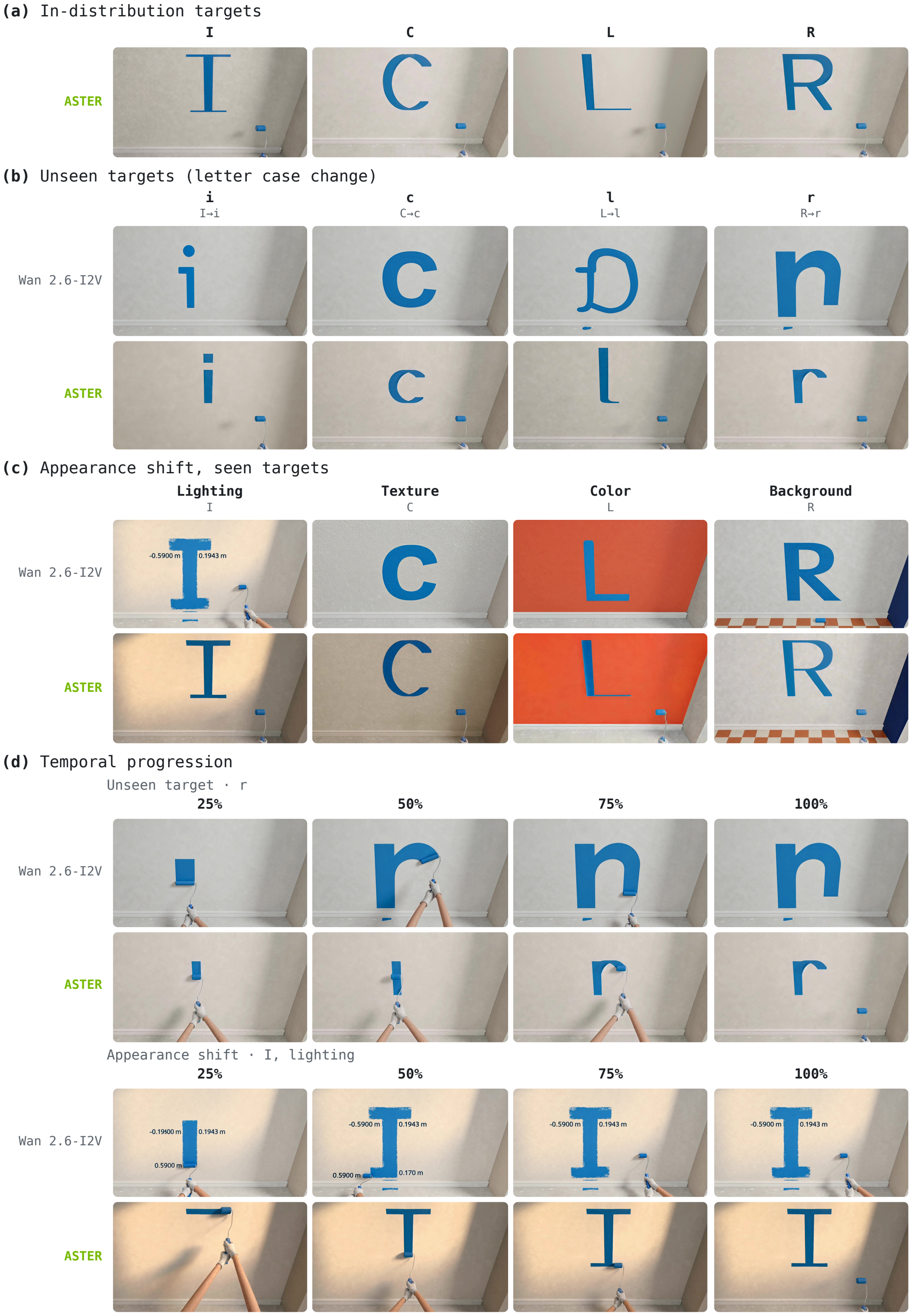}
\caption{\textbf{Painting: in-distribution capability and out-of-distribution generalization.}
(a) \method{} final frames for the four training targets. (b) Unseen targets from a
letter-case change. (c) Appearance shifts on seen targets. (d) Temporal progression at
matched fractions of the generated duration. Numeric text in some \wanbaseline{} frames
is model-generated from the prompt.}
\label{fig:qual-ood-painting}
\end{figure}

\begin{figure}[p]
\centering
\includegraphics[page=3,width=\linewidth,height=0.85\textheight,keepaspectratio]{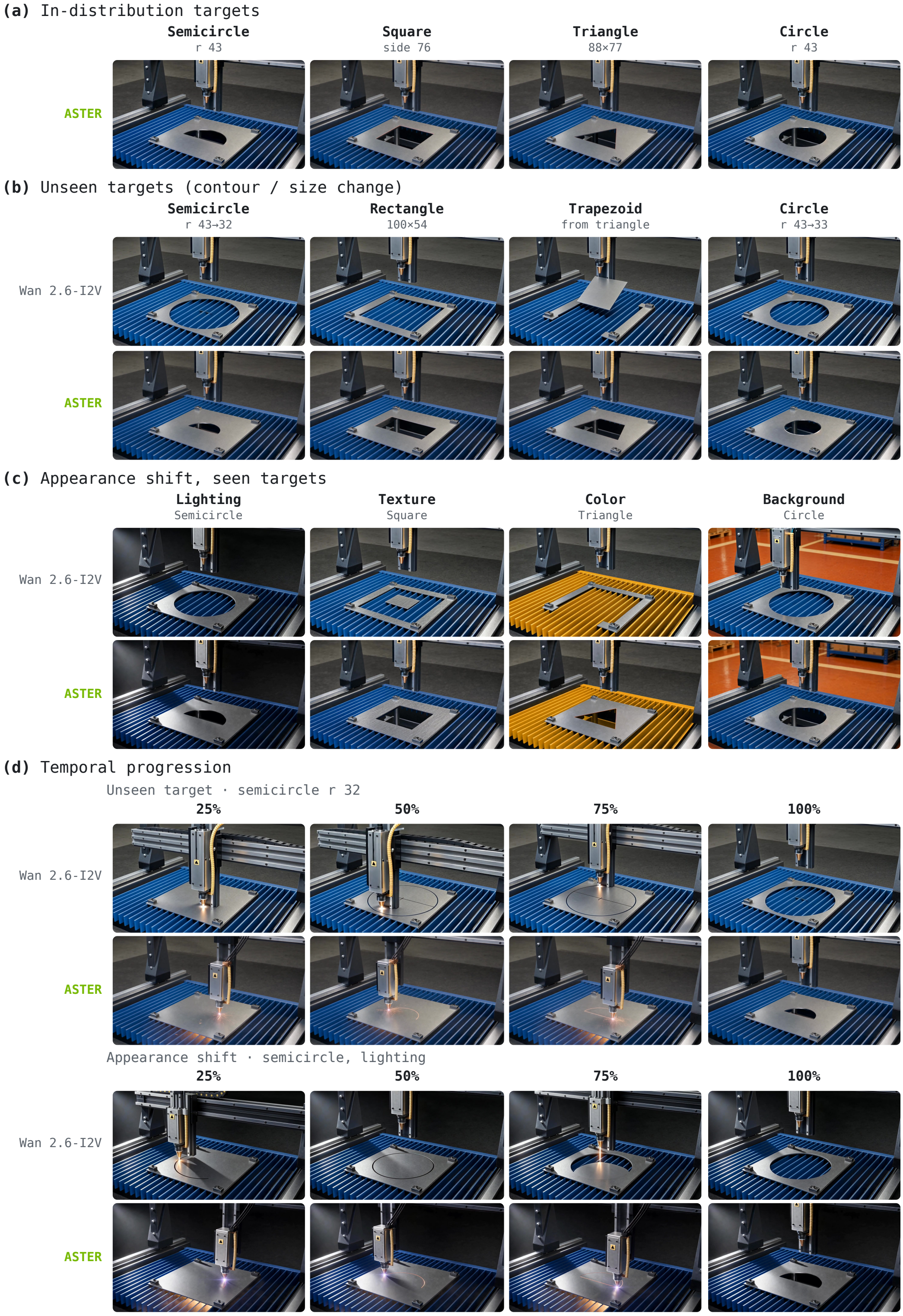}
\caption{\textbf{Laser cutting: in-distribution capability and out-of-distribution generalization.}
(a) \method{} final frames for the four training contours. (b) Unseen targets from a
contour or size change. (c) Appearance shifts on seen targets. (d) Temporal progression
at matched fractions of the generated duration. Dimensions in millimetres.}
\label{fig:qual-ood-cutting}
\end{figure}

Figures~\ref{fig:qual-ood-painting} and~\ref{fig:qual-ood-cutting} show seen targets, unseen targets, appearance shifts, and temporal progression for painting and laser cutting. The counts above include every generated video.

\FloatBarrier

\subsection{Appearance-transfer galleries}\label{app:ood-painting-gallery}
\begin{figure}[p]
\centering
\includegraphics[width=396pt]{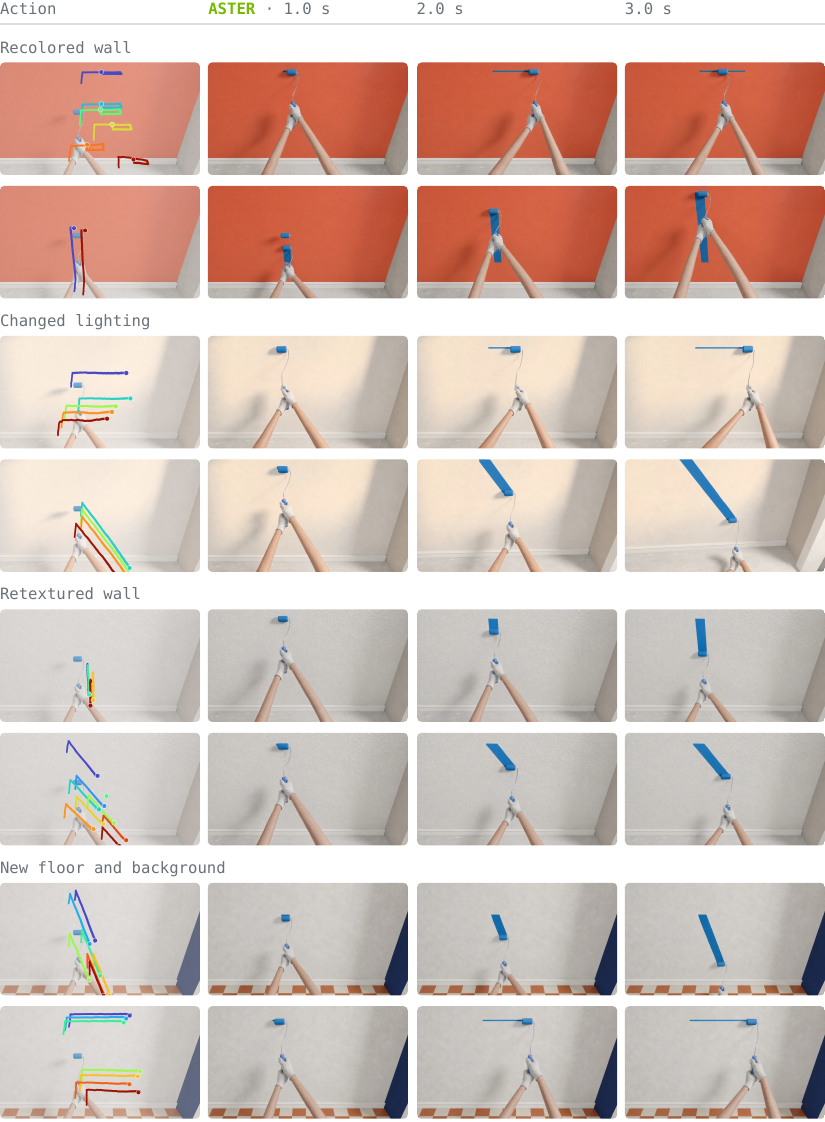}
\caption{\textbf{Painting under appearance changes.} The supplied point flow and camera are fixed; only the first image is edited. \emph{Action} shows the point flow on the edited image. Selected clean cases, two per appearance change.}
\label{fig:ood-painting-appearance}
\end{figure}

\begin{figure}[p]
\centering
\includegraphics[width=396pt]{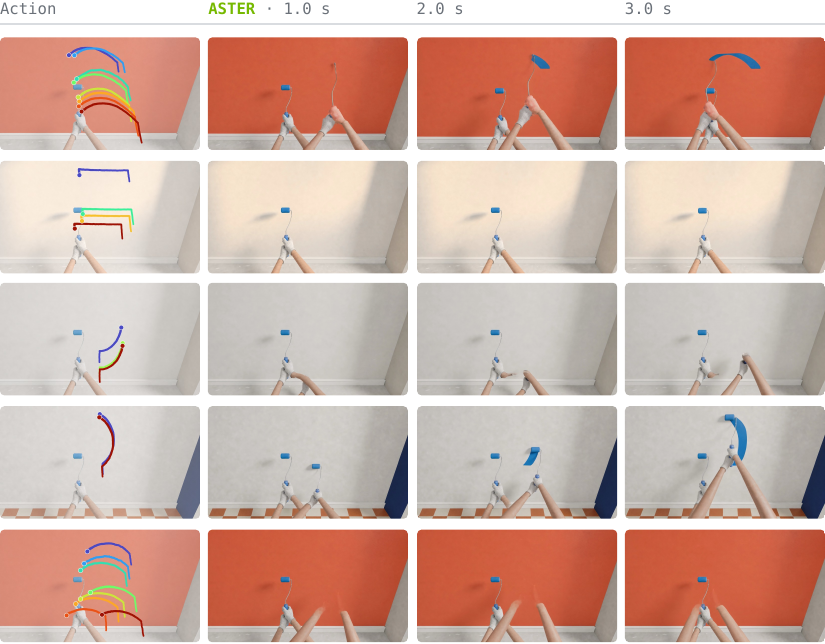}
\caption{\textbf{Painting failures.} All five clips rated as failures. In rows 1, 3, and 4, a duplicated roller or arm carries out part of the motion; in rows 2 and 5, the roller does not follow the motion and no paint is deposited.}
\label{fig:ood-painting-failures}
\end{figure}

\begin{figure}[p]
\centering
\includegraphics[width=396pt]{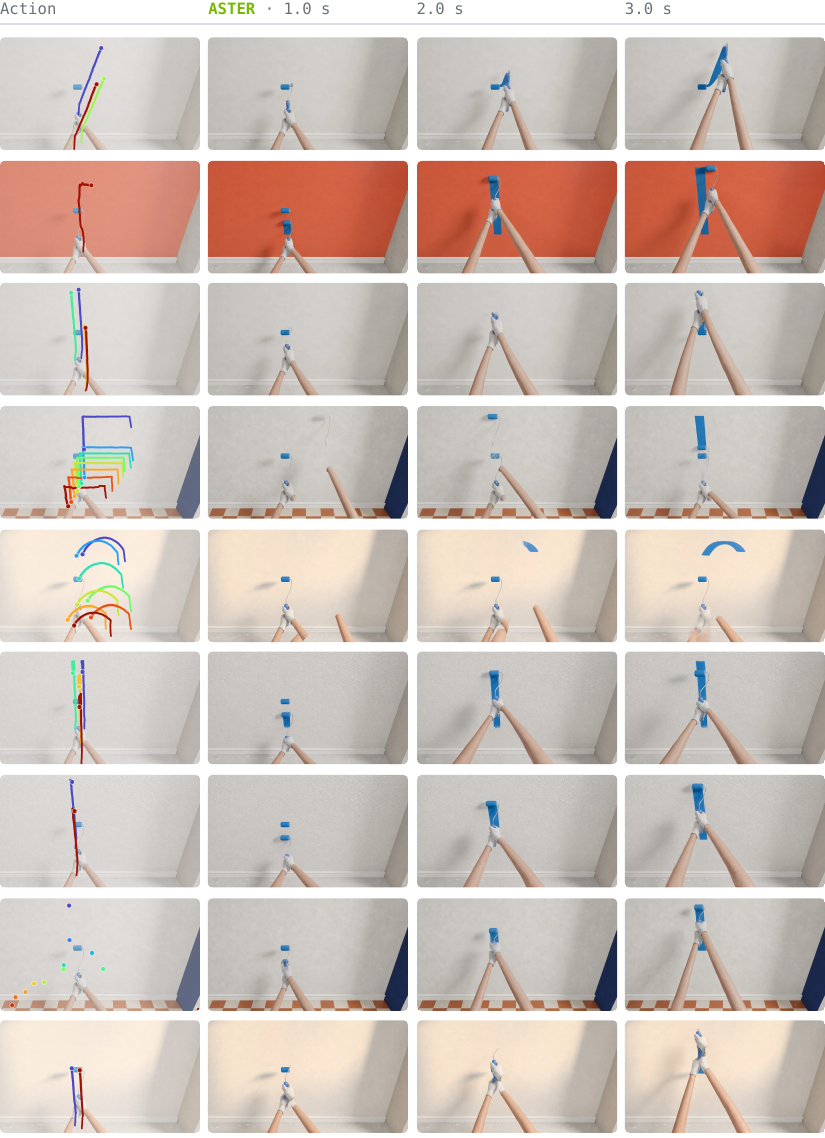}
\caption{\textbf{Painting with minor artifacts.} All nine clips rated as having minor artifacts. The stroke largely follows the motion, but the roller briefly duplicates (rows 2, 4, 6, 7), paint appears late or faintly (rows 3, 9), an extra mark or arm appears (rows 1, 5), or the roller lags behind the hand (row 8).}
\label{fig:ood-painting-minor}
\end{figure}

Figures~\ref{fig:ood-painting-appearance}--\ref{fig:ood-painting-minor} come from a separate painting probe of 26 short clips (3\,s each). Each clip keeps a point flow and camera annotated from a generated painting video and replaces only the first image, either with a standardized rendering or with an edit to the wall color, lighting, wall texture, or floor and background. On inspection, 12 clips are clean, 9 show minor artifacts, and 5 fail; we show every clip with artifacts or failures. The failures are consistent with the misregistration in Appendix~\ref{app:ood-misregistration}. These ratings are author judgments, separate from the blinded scoring above.

\FloatBarrier

\FloatBarrier

\section{Additional qualitative results}\label{app:qualitative}
This appendix collects qualitative comparisons with the baselines and further examples after task-focused post-training.

\subsection{Comparison with baselines}\label{app:qual-baselines}
\begin{figure}[p]
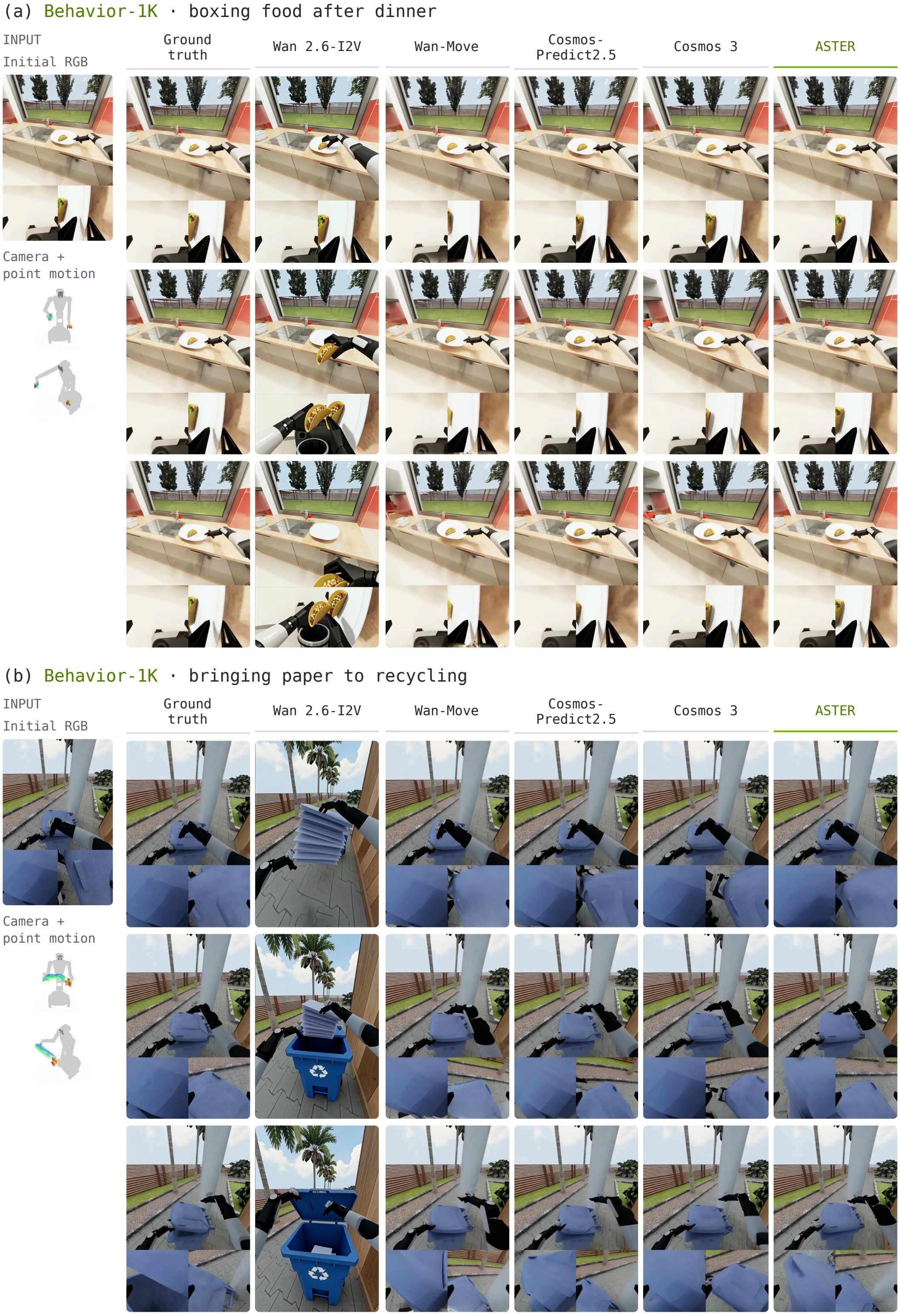

\centering
\includegraphics[page=2,width=396pt]{figures/artwork/comparisons.pdf}
\par\vspace{6pt}
\includegraphics[page=3,width=396pt]{figures/artwork/comparisons.pdf}
\caption{Qualitative prediction on \behavior{}: (a) boxing food after dinner and (b) bringing paper to recycling. Each case shows initial RGB and input geometry at left, followed by ground truth and five model predictions at three selected moments. Rows progress in time. \wanbaseline{} is matched by relative clip progress, not physical time.}
\label{fig:qual-robot-01}
\end{figure}

\begin{figure}[p]
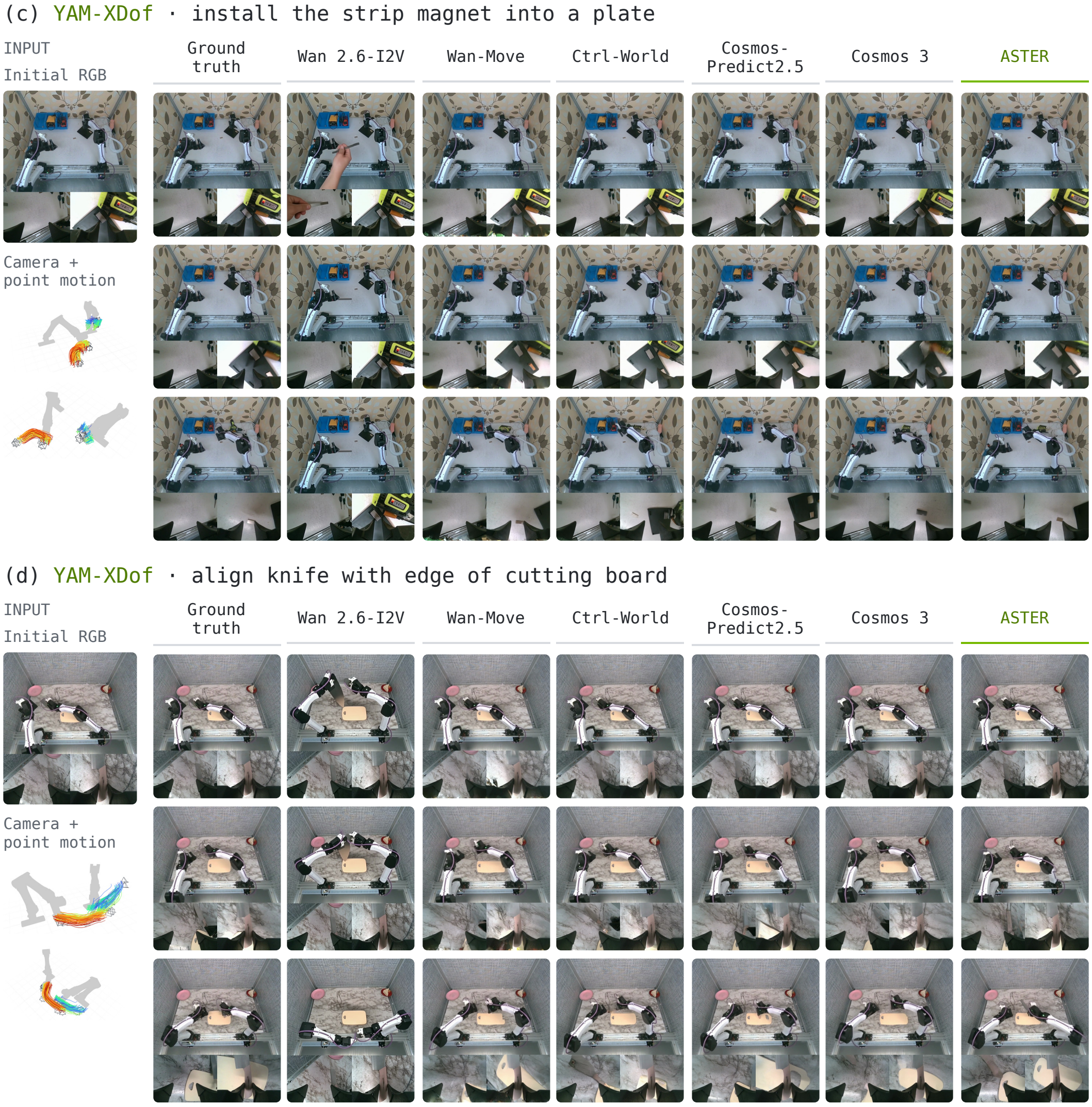

\centering
\includegraphics[page=4,width=396pt]{figures/artwork/comparisons.pdf}
\par\vspace{6pt}
\includegraphics[page=5,width=396pt]{figures/artwork/comparisons.pdf}
\caption{Qualitative prediction on \yamxdof{}: (c) installing a strip magnet into a plate and (d) aligning a knife with the edge of a cutting board. The original multi-view images are retained, allowing the object and manipulator configuration to be compared across the three displayed moments. Frame alignment follows Figure~\ref{fig:qual-robot-01}; Ctrl-World is additionally shown in this robot-conditioned setting.}
\label{fig:qual-robot-02}
\end{figure}

\begin{figure}[p]
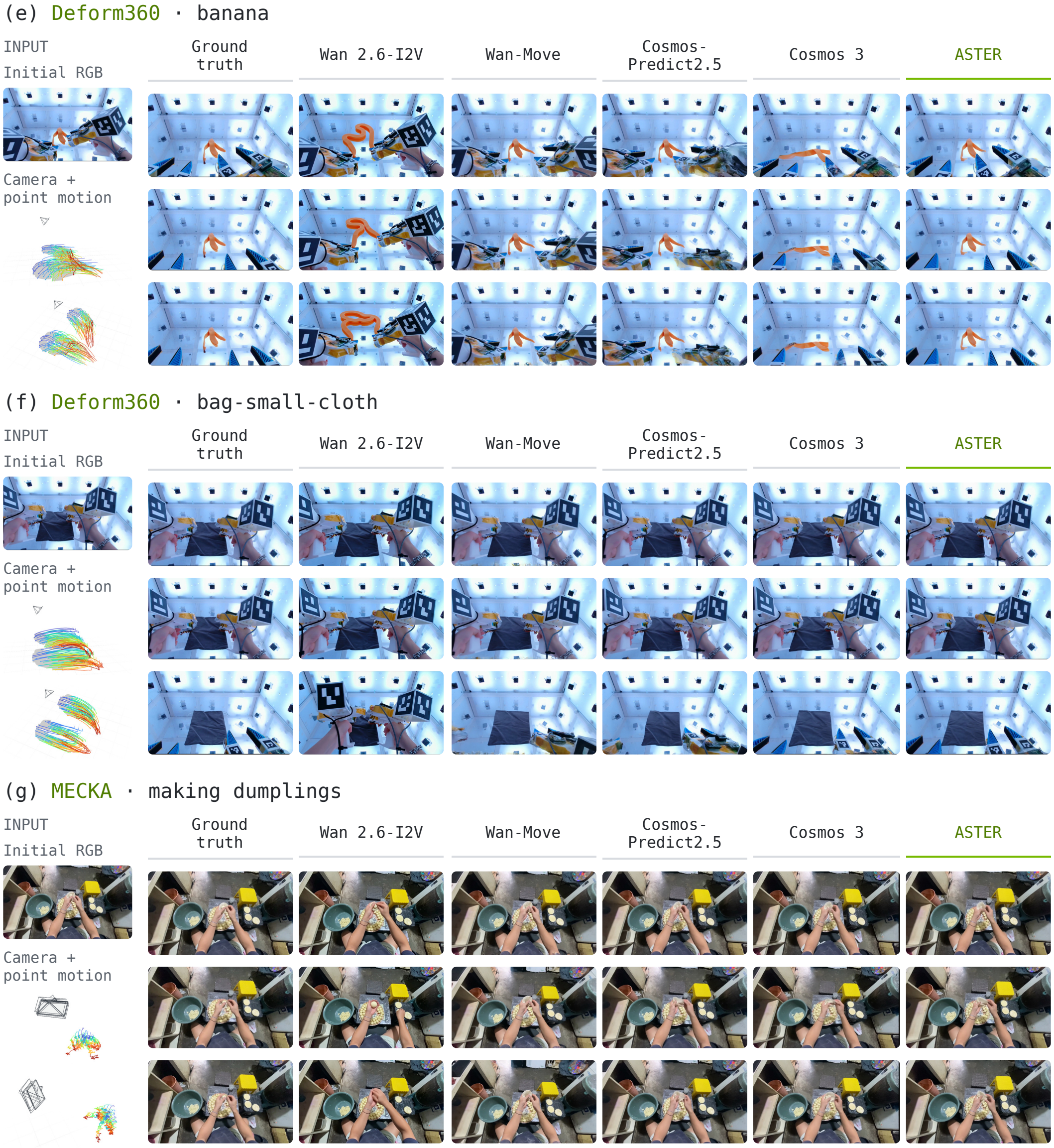

\centering
\includegraphics[page=6,width=396pt]{figures/artwork/comparisons.pdf}
\par\vspace{6pt}
\includegraphics[page=7,width=396pt]{figures/artwork/comparisons.pdf}
\par\vspace{6pt}
\includegraphics[page=8,width=396pt]{figures/artwork/comparisons.pdf}
\caption{Deformable and hand--object interactions: (e) the Deform360 banana example, (f) the Deform360 cloth-bag example, and (g) MECKA dumpling preparation. These views expose differences in object shape and hand--object configuration. Geometry visualizes the supplied conditioning, not motion recovered from generated frames. Columns and alignment follow Figure~\ref{fig:qual-robot-01}.}
\label{fig:qual-robot-03}
\end{figure}

\begin{figure}[p]
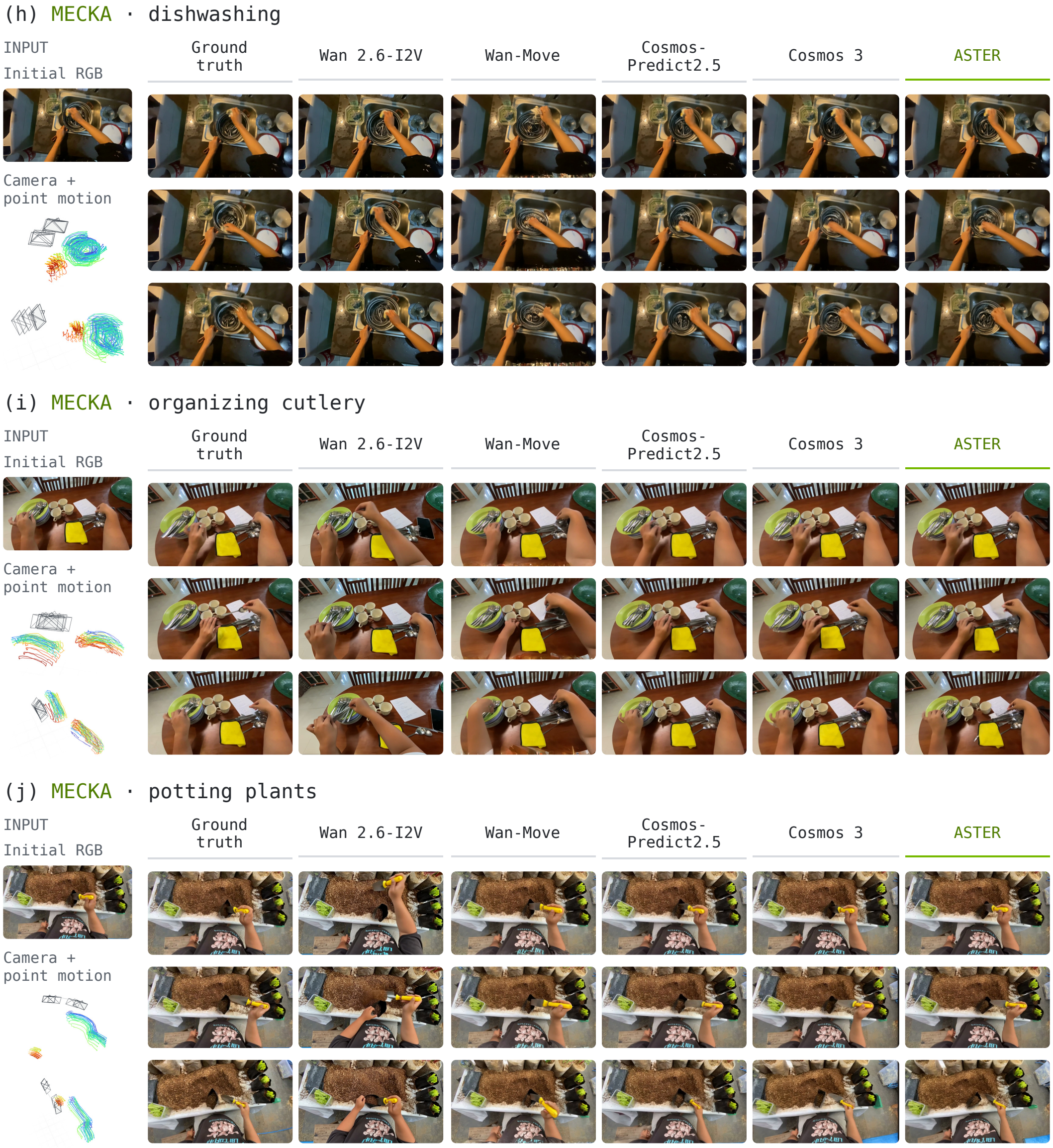

\centering
\includegraphics[page=9,width=396pt]{figures/artwork/comparisons.pdf}
\par\vspace{6pt}
\includegraphics[page=10,width=396pt]{figures/artwork/comparisons.pdf}
\par\vspace{6pt}
\includegraphics[page=11,width=396pt]{figures/artwork/comparisons.pdf}
\caption{Qualitative prediction on MECKA: (h) dishwashing, (i) organizing cutlery, and (j) potting plants. Each case retains all model outputs and the same three selected moments, with initial RGB and geometry shown separately. Columns and alignment follow Figure~\ref{fig:qual-robot-01}.}
\label{fig:qual-robot-04}
\end{figure}

\begin{figure}[p]
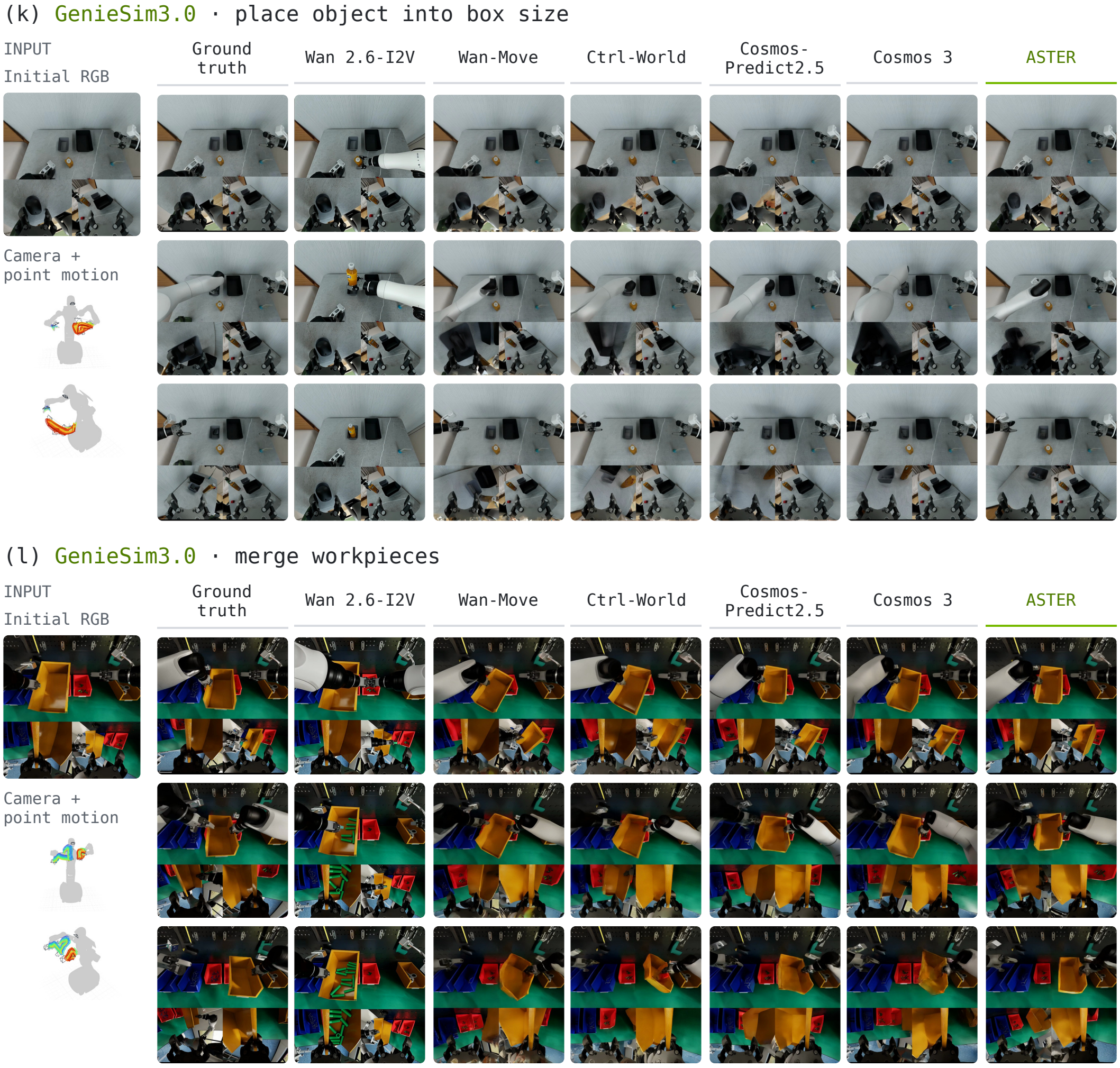

\centering
\includegraphics[page=12,width=396pt]{figures/artwork/comparisons.pdf}
\par\vspace{6pt}
\includegraphics[page=13,width=396pt]{figures/artwork/comparisons.pdf}
\caption{Simulated manipulation in \geniesim{}: (k) placing an object into a box and (l) merging workpieces. Original multi-view composites are retained. Frame alignment follows Figure~\ref{fig:qual-robot-01}; Ctrl-World is additionally shown in this robot-conditioned setting.}
\label{fig:qual-robot-05}
\end{figure}

Trainable systems in Figure~\ref{fig:main-comparison} use the matched fine-tuning protocol below; Table~\ref{tab:main} uses its separate benchmark protocol.
Figures~\ref{fig:qual-robot-01}--\ref{fig:qual-robot-05} show 12 selected windows from \behavior{}, \yamxdof{}, Deform360, MECKA, and \geniesim{}, spanning multi-view robot manipulation, deformable objects, and human hand--object interaction. Each case shows the initial RGB, the supplied point flow and camera, and three later moments for the ground truth and five model outputs, with Ctrl-World additionally shown for the comparable robot-conditioned settings (\yamxdof{} and \geniesim{}). The point-flow visualization shows the conditioning input, not motion recovered from the generated video. Outputs share frame indices, except that \wanbaseline{} is aligned by relative clip progress rather than physical time.

\paragraph{Comparison protocol.}
For these qualitative comparisons, we fine-tune each trainable baseline from its released checkpoint using the same data mixture and sampling proportions as \method{}, with matched training steps and GPU-hour budgets. Each keeps its own conditioning interface: image-plane point trajectories for \wanmove{} \citep{chu2025wanmove} and numerical robot-action sequences for \ctrlworld{} \citep{guo2025ctrlworld} in the comparable robot-conditioned settings. \wanbaseline{} is available only through its API, so we use it as released: a strong image-to-video reference without fine-tuning or an action pathway.

\paragraph{Observations.}
The examples show differences that aggregate metrics do not localize. Figure~\ref{fig:main-comparison} shows two of these cases in the main text. In the Deform360 banana example (Figure~\ref{fig:qual-robot-03}e), \method{} preserves the separated lobes of the manipulated object, whereas \basemodel{} produces an elongated band. The MECKA examples expose differences in hand--object configuration across views and time.

\FloatBarrier

\FloatBarrier

\subsection{Further post-training examples}\label{app:qual-posttraining}
\begin{figure}[htbp]
\centering
\includegraphics[page=2,width=\linewidth]{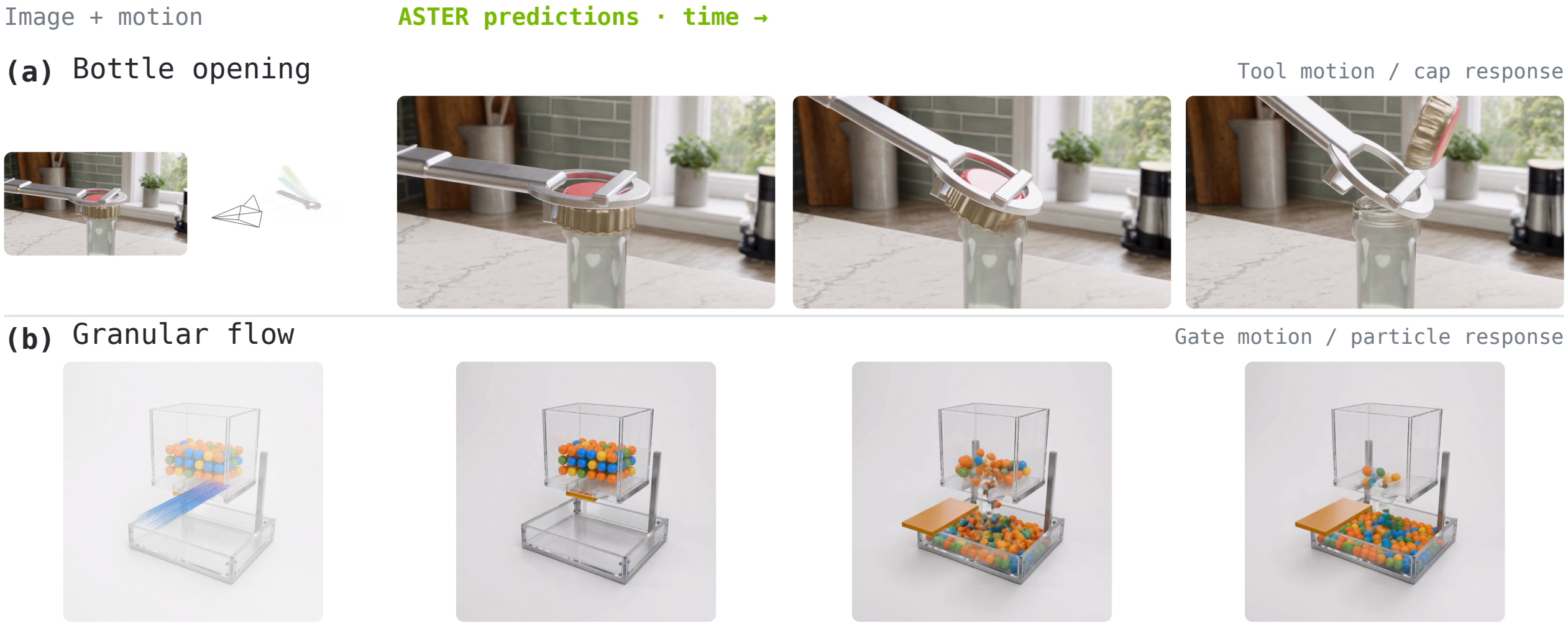}
\caption{\textbf{Further scene responses after task-focused post-training.} Two more examples from the collection of Figure~\ref{fig:capabilities}, in the same layout: an opener lifts a bottle cap, and an opened gate releases falling particles. The cap and the particles are predicted, not supplied.}
\label{fig:capabilities-appendix}
\end{figure}

\begin{figure}[p]
\centering
\includegraphics[page=3,width=396pt]{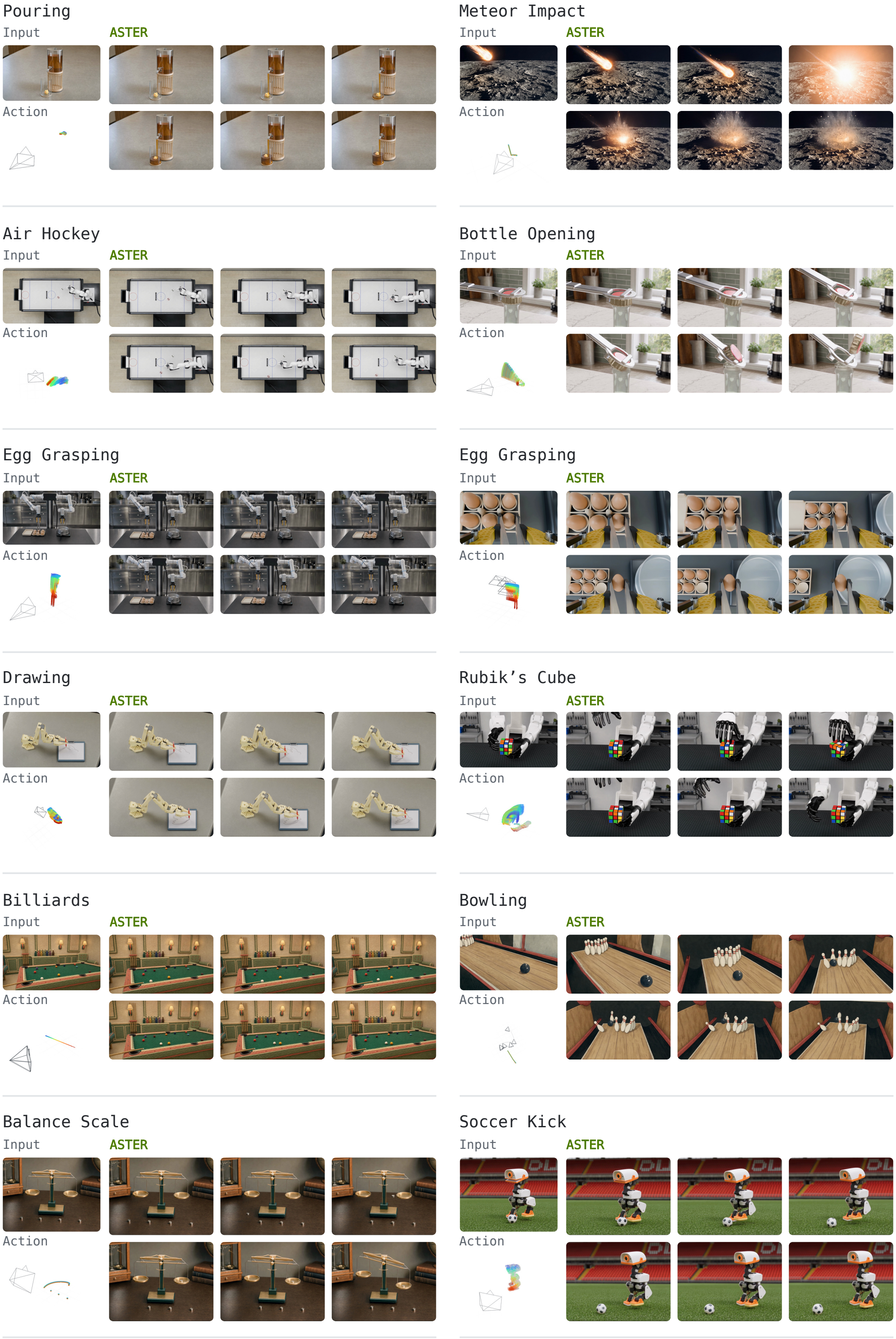}
\caption{\textbf{Interaction prediction after adaptation.} Each task shows an initial image (Input), a visualization of the supplied point motion and camera geometry (Action), and six selected \method{} prediction frames. Pouring and Meteor Impact each combine frames from two source windows, rather than a single continuous rollout.}
\label{fig:qual-hq-geometric}
\end{figure}

\begin{figure}[p]
\centering
\includegraphics[width=384pt]{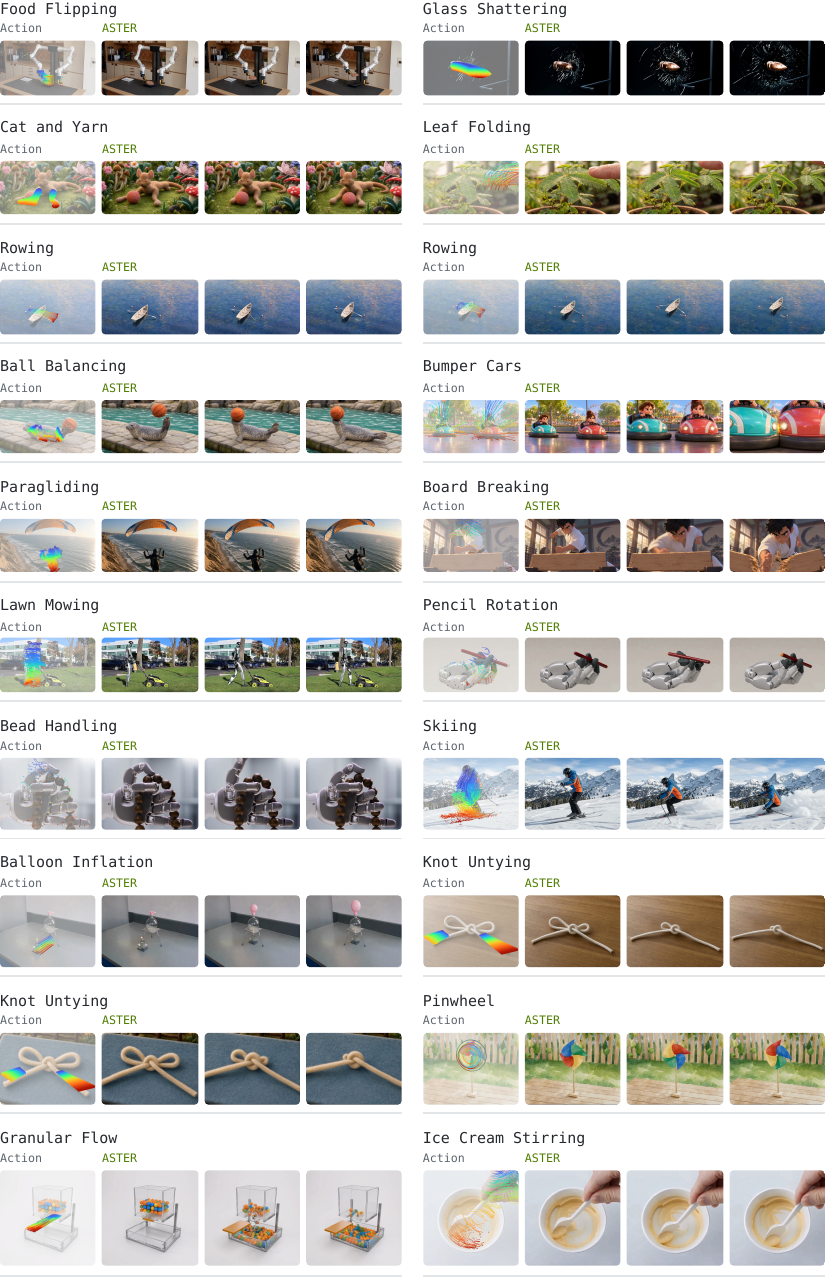}
\caption{\textbf{Further adaptation examples with projected motion.} Each task shows the supplied motion overlaid on the initial image (Action), followed by three selected \method{} prediction frames. The overlay shows the supplied query, not a predicted output.}
\label{fig:qual-hq-projected}
\end{figure}

Figure~\ref{fig:capabilities} in the main text selects four single-window examples from this collection, and Figure~\ref{fig:capabilities-appendix} shows two more in the same layout. The complete geometric and projected-motion galleries, Figures~\ref{fig:qual-hq-geometric} and~\ref{fig:qual-hq-projected}, retain all original selected predictions across contact interactions, fluid and granular motion, and deformable objects, including pouring, bottle opening, bowling, leaf folding, knot untying, and stirring. The two figures display the supplied motion either as a separate point-flow illustration or as tracks projected onto the initial image; these are visualization choices, not different model interfaces.

\FloatBarrier

\section{Limitations and future directions}\label{app:limitations}
\method{} is a study of an interaction interface and of how pretraining through it scales. This section collects what that scope leaves open and where we think the most useful next steps lie.

\subsection{From a predictor to an interactive simulator}\label{app:limit-interactive}
\method{} denoises each window jointly over time with many sampling steps, which suits offline prediction but not interaction at control rates. The usual path from such a model to an interactive simulator is well established: train a causal variant with teacher forcing \citep{chen2024diffusionforcing,yin2025causvid}, reduce the gap between training and rollout with self forcing \citep{huang2025selfforcing}, and shorten sampling with step or guidance distillation \citep{meng2023guideddistill}. None of these steps changes the action interface, so they compose with it. A fast, causal \method{} would allow closed-loop rollouts with a policy in the loop, which is where an interaction-level simulator is most useful.

\subsection{Visual fidelity and the backbone}\label{app:limit-fidelity}
Generated videos still show artifacts, most often when the supplied motion and the visible mover disagree, for example a duplicated hand or tool (Appendix~\ref{app:ood-misregistration}). Much of the visual quality comes from the pretrained video model, and we trained on a single backbone. We also applied no preference or reinforcement post-training, which has improved fidelity and instruction following in other video models \citep{liu2025videodpo}. The interface adds a residual on the token grid and adapts key and value projections, and nothing in it is specific to \basemodel{}, so stronger backbones and these post-training methods should carry over directly.

\subsection{What a kinematic action can express}\label{app:limit-kinematic}
The action specifies the mover's trajectory: where it goes and when. Because $P$ stores timestamped interval velocities (Appendix~\ref{app:temporal}), the same path traversed at different speeds is a different input, so impact speed is part of what the model conditions on. What the action does not express is force. Two pushes that move the mover identically but press with different stiffness, as in impedance or force control, look the same to the model. Adding contact force or stiffness as further fields on the same token grid is a natural extension, provided data that records them.

\subsection{Physics that cannot be seen}\label{app:limit-invisible}
A video model learns only consequences that change pixels. A change in temperature, friction, or mass that leaves the scene looking the same gives the model nothing to learn from, and it can infer such properties only through their visible effects. Text already enters \method{} through a frozen understanding path and could carry more of this knowledge: descriptions that state relative mass, friction, or material, or explicit physical-property annotations attached to training windows. How much such descriptions sharpen the scene response is an open and, we think, promising question.

\subsection{Measuring physical consistency}\label{app:limit-metrics}
Our quantitative metrics compare predictions with recorded futures, and the specified-task study adds human judgments of how a result forms. Neither directly measures physical correctness, which remains an open problem for video world models in general. Paired references for alternative actions, physics-aware metrics, and downstream policy evaluation would each strengthen this picture.

\end{document}